\documentclass{article}
\usepackage{microtype}
\usepackage{graphicx,booktabs}
\usepackage{hyperref}

 \usepackage[preprint]{icml2027}
 \hypersetup{pdfsubject={Preprint}}
 \usepackage{etoolbox}
 \patchcmd{\printAffiliationsAndNotice}{Correspondence to:}{\newline First author email:}{}{\errmessage{Contact label not found}}
 \makeatletter
 \newcommand{\firstauthoremail}[1]{\gdef\icmlcorrespondingauthor@text{\href{mailto:#1}{\mbox{#1}}}}
 \makeatother
\usepackage{amsmath,amssymb,amsthm,mathtools}
\usepackage[capitalize,noabbrev]{cleveref}
\newtheorem{theorem}{Theorem}
\newtheorem{proposition}[theorem]{Proposition}
\newtheorem{lemma}[theorem]{Lemma}

\newcommand{\E}{\mathbb E}
\newcommand{\Prb}{\mathbb P}
\newcommand{\KL}{\operatorname{KL}}

\newcommand{\Var}{\operatorname{Var}}
\newcommand{\eps}{\varepsilon}
\newcommand{\I}{\mathbf{1}}
\newcommand{\avg}{\mathsf{Av}}
\newcommand{\plan}{T_{\mathrm{plan}}}
\newcommand{\adapt}{T_{\mathrm{seq}}}
\newcommand{\two}{T_{\mathrm{two}}}
\newcommand{\resHigh}{21.29}
\newcommand{\resRecheck}{4.91}

\newcommand{\resCount}{90,272}
\newcommand{\resMiss}{45}
\newcommand{\resCapped}{2}
\newcommand{\resNsep}{8}
\newcommand{\resNsettings}{1,350}
\newcommand{\resNcells}{1,074}
\newcommand{\resNpan}{358}
\newcommand{\resNwin}{5}
\newcommand{\resAbort}{92.3}
\newcommand{\resArchiveImprovement}{15.5}

\newcommand{\resNewImprovement}{17.2}

\newcommand{\resNewCells}{108}
\newcommand{\resMonte}{16,384}
\newcommand{\resSimClear}{1,062}
\newcommand{\resBreaks}{3}

\newcommand{\resWeakWin}{53}
\newcommand{\resOriginal}{2.5311}
\newcommand{\resIdeal}{2.5307}
\newcommand{\resFloorWins}{760}

\newcommand{\resSmoothHalf}{2.0}
\newcommand{\resSmoothOne}{0.7}
\newcommand{\resHardN}{225}
\newcommand{\resHardWins}{164}

\newcommand{\resPredErr}{0.0097}

\newcommand{\resMinDiff}{4.66}
\newcommand{\resGenerated}{532,737}
\newcommand{\resRefs}{156,672}

\newcommand{\resLiveWinsI}{12}

\newcommand{\resIntervalI}{[-0.556,-0.405]}
\newcommand{\resDeltaI}{-0.481}

\newcommand{\resLiveWinsII}{22}

\newcommand{\resIntervalII}{[-0.354,-0.174]}
\newcommand{\resDeltaII}{-0.265}
\newcommand{\resPlanWinsOld}{903}
\newcommand{\resPlanCellsOld}{990}
\newcommand{\resStopWinsOld}{317}
\newcommand{\resPlanWinsNew}{96}
\newcommand{\resPlanCellsNew}{108}
\newcommand{\resStopWinsNew}{33}

\newcommand{\resAlphaMean}{13.02}
\newcommand{\resGivenpooled}{0.942}
\newcommand{\resGivencorrected}{0.229}

\icmltitlerunning{The Value of Feedback in Measuring Model Regressions}
\begin{document}
\twocolumn[
\icmltitle{The Value of Feedback in Measuring Model Regressions}
 \icmlsetsymbol{equal}{*}
\icmlsetsymbol{corr}{\textdagger}
\begin{icmlauthorlist}
  \icmlauthor{Xinche Zhang}{bme,brain,equal}
  \icmlauthor{Jinhao Li}{brain,shenyuan,equal}
  \icmlauthor{Zhiyuan Ma}{bme,brain}
  \icmlauthor{Zhongye Xia}{bme,brain}\\[3pt]
  \icmlauthor{Runmin Gan}{bme}
  \icmlauthor{Tianlin Huo}{baai,corr}
  \icmlauthor{Sen Song}{bme,brain,corr}
\end{icmlauthorlist}
\icmlaffiliation{bme}{School of Biomedical Engineering, Tsinghua University, Beijing, China.\enspace}
\icmlaffiliation{brain}{Tsinghua Laboratory of Brain and Intelligence, Tsinghua University, Beijing, China.\enspace}
\icmlaffiliation{shenyuan}{Shenyuan Robotics.\enspace}
\icmlaffiliation{baai}{Beijing Academy of Artificial Intelligence (BAAI), Beijing, China}
\firstauthoremail{zhang-xc24@mails.tsinghua.edu.cn}

\icmlkeywords{sample complexity, adaptive sampling, model evaluation, minimax estimation}
\vskip 0.14in
]
\printAffiliationsAndNotice{\textsuperscript{*}Equal contribution.\quad\textsuperscript{\textdagger}Co-corresponding authors.\newline}
\begin{abstract}
A model can improve overall while becoming less reliable on some questions. We ask how many calls suffice to estimate the average drop in success probability, counting gains as zero. Let $\rho$ bound the frequency of an old success paired with a new failure on a bank of $N$ questions. For rare flips and error proportional to $\rho$ but below $\rho/2$, one round of feedback attains the minimax order $1/\rho$ of calls. Planning all calls in advance costs an extra factor of order $1+\log\min\{N,1/\rho\}$, even given exact aggregate frequencies of paired outcomes. At higher precision, preplanned cost can keep growing with bank size after sequential cost stabilizes. In simulations with newly collected choice probabilities, our two-batch estimator reduces mean RMSE by \resNewImprovement\% over balanced sampling. Early stopping does better in two free-response studies but can miss nearly all the loss when flips are rare.
\end{abstract}

\section{Introduction}
Suppose a model answers a question correctly and its replacement gets it wrong. Should we count this \emph{flip} as a regression? If both models pass with probability $1/2$, two independent answers produce exactly this outcome a quarter of the time. Now suppose we know the frequencies of \emph{all four} paired outcomes with no sampling error. How much of the apparent loss can we attribute to a drop in the underlying success probabilities?

\begin{figure}[t]
\centering
\includegraphics[width=.98\linewidth]{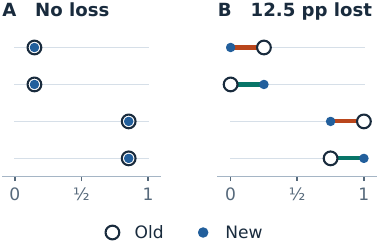}
\caption{Each row represents a quarter of a benchmark. The horizontal axis gives the probability of a correct response. In both banks, each model passes half the time, and an independent pair has probabilities $(3,1,1,3)/8$ for outcomes $00,01,10,11$. In A the models agree on every probability. In B half the questions lose 25 percentage points and half gain as much.}\label{fig:same}
\end{figure}

\Cref{fig:same} shows two banks with identical frequencies. One has no loss and the other has the largest loss the table allows. Distinguishing such cases can require many retests. To measure cumulative declines during reinforcement learning, \citet[Appendix F.1]{shen} use up to 160 answers per prompt per checkpoint.

For a single transition between checkpoints we measure
\begin{equation}\label{eq:R}
 R=\frac{1}{N}\sum_{i=1}^N(p_i-q_i)_+,
\end{equation}
where $p_i$ and $q_i$ are old and new success probabilities on question $i$, and $(x)_+=\max(x,0)$. An ideal selector that knows which model is better for each question, but must choose before seeing the answer, would gain exactly $R$ over always using the new model \citep{routing,fowler}. Both interpretations put the positive part \emph{inside} the average. An improvement elsewhere cannot erase a loss on this question.

On two benchmarks the flip rate overstates $R$ by at least \resMinDiff{} percentage points in all four comparisons. Even so, fresh answers confirm a positive loss in three of them (\cref{tab:audit}).

\paragraph{What does feedback buy?}
An evaluator can choose unequal repetition counts in advance and compute any statistic of the answers. Allowing a single decision about retests after observing the first batch can save a logarithmic factor in calls. Even the exact paired table conceals whether flips are spread across the bank or concentrated on a handful of items. Each case calls for a different depth of retesting.

Once a candidate is found, even the sign of a small change can be expensive to resolve. \citet[Appendix G]{lab} give sharp rates for the same loss on independently drawn tasks. On a fixed bank with rare flips, we find two distinct thresholds. Between them, adding questions increases the cost of the best fixed schedule while leaving the sequential cost within a constant factor.

\paragraph{How should a retest count?}
A flip both directs calls to an informative question and provides evidence about its loss. Pooling all answers on that question can dilute the observation that prompted the retest. We separate the choice of \emph{which questions to revisit} from \emph{how to score them} and give a correction that retains the optimal order at fixed relative precision.

\section{What the evaluator can observe}\label{sec:model}
A bank consists of $N$ named items. A call specifies an item $i$ and a model, and returns a fresh independent Bernoulli score with mean $p_i$ or $q_i$. All probabilities are fixed. Write $\avg$ for the uniform average over the bank and $\E$ for expectation over observations and algorithmic randomness. On an item, put
\[
 a=p(1-q),\quad b=(1-p)q,\quad c=a+b.
\]
Thus an independent pair is old-only with probability $a$, new-only with probability $b$, and disagrees with probability $c$. We assume only that $\alpha=\avg a\le\rho$, for a known $0<\rho\le1$. Taking $\rho=1$ needs no prior information. The bound is on an observable event, averaged over the bank. It limits neither every $a_i$ nor the frequency of new-only successes.

\paragraph{How much is known from the table?}
Let $P_{xy}$ denote the population probability of scores $(x,y)$ on a uniform item, with the item identity marginalized out. In particular, $P_{10}=\alpha$. The difference
\begin{equation}\label{eq:over}
 \alpha-R=\avg\min(a,b)
\end{equation}
is the part of the flip rate explained by disagreement in both directions on the same items. Equivalently, $R$ is the smallest old-only probability if we can couple the two binary outcomes separately within each item. Thresholding a shared uniform draw at $p_i$ and $q_i$ attains it.

\begin{proposition}[What a paired table identifies]\label{prop:id}
Let $m=\min\{P_{10},P_{01},\sqrt{P_{00}P_{11}}\}$. Then
\[
                  P_{10}-m\le R\le P_{10}.
\]
Every value in this interval occurs for some weighted population with the given table.
\end{proposition}

\begin{proof}
The first two bounds on $\alpha-R$ follow from \eqref{eq:over}. The third follows by averaging $\min(a,b)\le\sqrt{ab}$, using $ab=pq(1-p)(1-q)$ and Cauchy--Schwarz. For any $0\le t\le m$, assign masses $P_{10}-t$ and $P_{01}-t$ to deterministic items of types $10$ and $01$. The remaining symmetric table, with diagonals $P_{00},P_{11}$ and off-diagonals $t$, can be generated entirely by tied items $p=q$. Indeed, after normalizing by its mass $D>0$, the required first and second moments of $p$ are $(P_{11}+t)/D$ and $P_{11}/D$. The second lies between the square of the first and the first, so mixing a constant with a Bernoulli variable of that same mean suffices. Zero remaining mass requires no construction. The resulting loss is $P_{10}-t$.
\end{proof}

Weighted sharpness does not imply exact attainability with any prescribed number of equally weighted items. Our complexity results use equally weighted, finite banks throughout. In \cref{fig:same}, bank A has tied probabilities $(1\pm1/\sqrt{2})/2$ in equal proportions. Bank B uses $(p,q)$ equal to $(1/4,0),(0,1/4),(1,3/4),(3/4,1)$. The two endpoints are thus attainable with four items.

\paragraph{Designs and risk.}
A \emph{planned} design chooses its entire list of queries before seeing scores. The list can be randomized, unbalanced and arbitrarily heterogeneous. A \emph{two-batch} design can choose the second list after seeing all scores from the first. A \emph{sequential} design can change the next query after each score, switching freely between models and items. All three may use any joint estimator, including biased estimators. Each call costs one, so a pair costs two.

For each design let $T$ be the least deterministic cap on calls for which some procedure satisfies
\begin{equation}\label{eq:risk}
 \sup_{\substack{(p,q)\in[0,1]^{2N}\\ \avg a\le\rho}}
 \Prb\{|\widehat R-R|>\eps\}\le 1/4 .
\end{equation}
Use subscripts $\mathrm{plan},\mathrm{two},\mathrm{seq}$ for the three caps. The evaluator knows $(N,\rho,\eps)$. Where specified, it also knows $P$. This is different from observing the law conditional on each ID, which would disclose the answer.

\section{When one round of feedback suffices}\label{sec:two}
Consider an audit with an error tolerance that is a fixed fraction $\tau$ of the largest possible loss $\rho$. This is an absolute error requirement even if the true loss is zero. For $\tau\ge1/2$ the midpoint $\rho/2$ already works. The entire nontrivial range has a simple characterization.

\begin{theorem}[One round of feedback]\label{th:two}
For $N\ge8$, $0<\rho\le1/8$, fixed $0<\tau<1/2$ and $\eps=\tau\rho$,
\begin{align*}
 \adapt\asymp_\tau\two&\asymp_\tau 1/\rho,\\
 \plan&\asymp_\tau \frac{1+\log\min\{N,1/\rho\}}{\rho}.
\end{align*}
The lower bounds hold even on a subclass with a single publicly known table $P$ satisfying $P_{10}=P_{01}=\rho$.
\end{theorem}

When $N\ge1/\rho$, planning in advance costs a logarithmic factor in inverse rarity. If the bank stays small as $\rho$ decreases, the ratio stays bounded. These are worst-case rates. To understand how the first batch affects accuracy at a given budget, we start with an explicit procedure.

\subsection{Sampling questions in proportion to their risk}
Condition on seeing a disagreement on item $i$. Its direction is old-only with probability $\theta_i=a_i/c_i$ when $c_i>0$. The item loss factors as
\begin{equation}\label{eq:trig}
 (p_i-q_i)_+=a_i f(\theta_i),\quad
 f(t)=(2-1/t)_+,
\end{equation}
with $f(0)=0$ and zero contribution when $c_i=0$. The function takes values in $[0,1]$ and is 4-Lipschitz. The first factor is exactly the probability of a detectable event. The second asks how often this event wins a contest against the opposite type of disagreement.

\begin{table}[t]
\caption{The short pilot uses up to $B$ pairs ($2B$ calls), $B\rho\ge4$. A flag is an occurrence, so repeated IDs can receive independent follow-ups.}\label{tab:alg}
\centering\small
\begin{tabular}{@{}p{.19\linewidth}p{.75\linewidth}@{}}
\toprule
Pilot & Draw $m=\lfloor\sqrt{B/\rho}\rfloor$ uniform IDs with replacement. Query one pair per ID. Flag the $F$ old-only successes.\\[3pt]
Revisit & If $F=0$, return zero. Otherwise take $r=\lfloor(B-m)/F\rfloor$ new pairs per flag. Let $\hat\theta$ be the old-only fraction among fresh disagreements, using $1/2$ if none occur.\\[3pt]
Estimate & Return $m^{-1}\sum_{\rm flags} f(\hat\theta)$ projected onto $[0,\rho]$.\\
\bottomrule
\end{tabular}
\end{table}

We call this construction the \emph{short pilot}. Its expected number of flags is $m\alpha$, irrespective of how the disagreements are distributed across IDs. When $\alpha=\rho$, taking $B$ of order $1/\rho$ gives a constant expected number of flags that can each receive order $1/\rho$ further pairs.

The denominator in \cref{tab:alg} is the pilot size. Dividing by the number of flags would estimate a conditional average and lose the scale of the event. With exact $\theta$ the unprojected average has mean $R$ and variance at most $\rho/m$. With estimated directions, we obtain
\begin{equation}\label{eq:finite}
 \E|\widehat R-R|
 \le\sqrt{\rho/m}+\sqrt{\frac{8\rho(1+m\rho)}{B-m}}.
\end{equation}
The useful feature is the factor $\rho$ in \emph{both} terms. Items with nearly no disagreements take many pairs to assess, but rarely earn a follow-up. In fact $\avg(a/\sqrt c)\le\avg\sqrt a\le\sqrt\rho$ controls the cost of estimating the direction. The right side of \eqref{eq:finite} is at most $7\rho(B\rho)^{-1/4}$, so Markov's inequality gives the stated upper bound. \Cref{app:fixed} gives the calculation and a matching one-batch construction.

\subsection{Why several preplanned depths are necessary}
To make every plan expensive, we must hide the useful repetition depth while keeping the table fixed. Let a fraction $w$ of items be active. All others are deterministic ties. Choose $u\le1/2$ so that $wu(1-u)=\rho$, and put $h=2u(1-u)$. Within an active block, half the items have low probabilities and half are their complements. The low items are
\[
\begin{array}{ll}
 H_0: & (u,u)\text{ on all four},\\
 H_1: & (h,0),(h,0),(0,h),(0,h)
\end{array}
\]
in random order. In either world the two off-diagonal entries are $\rho$. Under $H_0$ the apparent losses all come from ties. Under $H_1$ every old-only success comes from an item with $q=0$ or $p=1$. Thus $R$ is zero or $\rho$, and an estimate within $\tau\rho$ distinguishes the worlds.

A useful call can be represented by a gate opening with probability $s=2u$ on an active block. Otherwise it emits the default low or high outcome. An open gate in a low block emits a fair bit under $H_0$. Under $H_1$ it emits zero on the zero arm and a bit with mean $1-u$ on the other arm. The hidden permutation makes a single opening almost uninformative for small $u$. Two openings allow the evaluator to learn a direction.

Suppose a plan makes $n_i$ calls on item $i$. After averaging over a random assignment of block positions, blocks with multiple openings contribute at most
\begin{equation}\label{eq:tent}
 32\rho\sum_{i:n_i>0} n_i\min\{s n_i,1/(s n_i)\}
\end{equation}
to the total variation distance between transcript laws. A call contributes most near $n_i=1/s$. On a geometric sequence of $s$ values the minimum in \eqref{eq:tent} sums to a constant. The contribution of single openings also has a bounded sum. Since one schedule must distinguish the two hypotheses at \emph{every} scale, the total cost grows in proportion to the number of scales. \Cref{app:fixed} proves the bounds with integer block sizes, including the lower bound for sequential designs.

\section{The cost of higher precision}\label{sec:joint}
At small $\eps/\rho$ the task changes. Finding items that disagree no longer suffices. The evaluator must also resolve small differences between the probabilities of the two directions. Define
\begin{align*}
 A&=\rho/\eps^2, & U&=(\rho/\eps)^2,\\
 L&=1+\log\min\{N,U\}, & P_*&=1+\log\min\{N,A\}.
\end{align*}
Estimating a mean with variance of order $\rho$ takes order $A$ draws. At flip rate $\rho$, these draws yield order $U=\rho A$ flips. The logarithms count the different depths of retesting that sequential ($L$) and preplanned ($P_*$) designs must accommodate.

\begin{theorem}[Joint minimax budgets]\label{th:joint}
There exists an absolute $\tau_0>0$ such that uniformly over $N\ge1$, $0<\rho\le1$ and $0<\eps/\rho\le\tau_0$,
\begin{equation}\label{eq:joint}
 \adapt\asymp A L,\qquad
 \plan\asymp A P_*(1+\log L).
\end{equation}
For $N\ge8$ both rates hold even if the class is restricted to a common known paired table with
\[
 P_{10}=P_{01}=\min\{\rho,1/8\},\quad
 \avg p=\avg q=4\lfloor N/8\rfloor/N .
\]
All constants in \eqref{eq:joint} are absolute.
\end{theorem}

\begin{figure}[t]
\centering
\includegraphics[width=.97\linewidth]{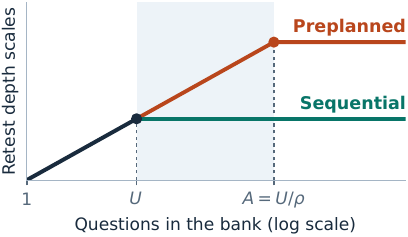}
\caption{\textbf{Only the preplanned budget grows in the shaded range.} We plot $L-1$ (sequential) and $P_*-1$ (preplanned) schematically. Both budgets in \eqref{eq:joint} include the factor $A$. The extra factor $1+\log L$ for fixed schedules is constant in this range.}\label{fig:levels}
\end{figure}

\paragraph{Three regimes.}
For $N\le U$, both designs face the same number of scales. A fixed schedule pays an extra iterated logarithm to resolve many possible gaps. For $U<N<A$, the sequential budget has reached its large-bank order, while the preplanned budget still grows with $N$ (\cref{fig:levels}). For $N\ge A$, both rates depend only on precision and rarity. With $\rho=1$ the thresholds coincide, recovering the population orders $\eps^{-2}\log(1/\eps)$ and $\eps^{-2}\log(1/\eps)\log\log(1/\eps)$ of \citet[Appendix G]{lab}.

For example, set $\eps=\rho/\log(1/\rho)$ as $\rho\to0$. Expanding the bank from $\lceil U\rceil$ to $\lceil A\rceil$ multiplies the optimal preplanned cost by order $\log(1/\rho)/\log\log(1/\rho)$ while leaving the sequential cost within a constant factor. This is the regime where the bank has enough questions to represent many directional gaps, yet their locations remain expensive to find without feedback.

The distinction between the two results concerns precision. \Cref{th:two} fixes $\tau$ and needs only two batches. \Cref{th:joint} allows $\eps/\rho$ to vanish and compares the two extremes of access to feedback. The short pilot in \cref{tab:alg} can then be inefficient (\cref{app:fixed}).

\subsection{How to attain the rates}
The estimator must find questions with disagreements and resolve which model wins more often on them. At a tie the empirical positive part has upward bias. Following \citet[Appendices C and G.2]{lab}, we classify the sign at several resolutions and use separate responses to value changes in that classification. At depth $n$, let $F_n$ indicate a positive decision and let $\hat v_n$ be an independent mean of signed pairs, scoring old-only as $+1$, new-only as $-1$ and agreements as zero. An increment is
\[
          Z_n=(F_n-F_{n/2})\hat v_n .
\]
Its expectation on an item is $(p-q)$ times the change in positive-decision probability. Summing expectations over doubling depths leaves only the finest decision. Thus one can estimate each increment on a different subset of items. Accurate estimates at all depths on every item would be wasteful. An item with a clear direction rarely changes decision, and a near-tie has little value when it does.

\paragraph{Sequential sampling.}
On a large bank, we count disagreements. An initial flip pays in expectation for the wait until further disagreements. A second waiting-time identity supplies a signed estimate of the value in \eqref{eq:trig}. Across all resolutions the variance contribution of an item, weighted by the resolution cost, is $O(a)$. At most $O(L)$ resolutions are needed. For $N<U$ we start with a deeper estimate on \emph{every} item. This removes sampling variance across IDs from the first level and reduces the remaining number of levels to $O(1+\log N)$.

\paragraph{Preplanned sampling.}
A fixed schedule must budget calls in advance. We use the first $K$ disagreements available in a fixed prefix and compare their signed sum with a threshold. Adjacent decisions share the prefix. Once both have seen $K$ disagreements the increment is identically zero. This ties the required threshold to $L$ even when $P_*$ is much larger. A cap on the disagreement count and the use of common prefixes are both important for this argument. \Cref{app:upper} gives the complete estimators, including hard budget truncation.

\subsection{Why even a sequential evaluator pays a logarithm}
The main lower bound hides a random signed gap $z$ in a group of four items. The low pair has probabilities
\[
 (u(1+z),u),\qquad (u(1-z),u).
\]
The other two items are their complements. Averaging cancels $z$ in every entry of the paired table, but the block loss is $u|z|/2$. This permits a change in the \emph{distribution of magnitudes} without leaking any change in the table, even on a finite bank. Each informative observation can be simulated by one sign of mean $z$.

Two priors move a little mass at each of $J$ geometrically spaced magnitudes $a_j$, with $J$ of order $L$. Their mean losses are separated, yet observing one sign gives identical laws. At depths shorter than $a_j^{-2}$ the likelihood perturbation begins at second order because the sign is hidden. For longer streams the information is limited by how often the evaluator reaches that depth. A stopped second-moment bound controls the sum of these two contributions even if an algorithm repeatedly switches items in response to the data.

More precisely, write $r=\min\{\rho,1/8\}$ and $\eta=\eps/r$. For two sign mixtures with mean magnitudes separated by $20\eta$, \cref{lem:stream} bounds the KL divergence between their observed prefixes. If $M$ is any bounded stopping time, and $n$ a deterministic depth, then
\begin{align*}
 {\rm KL}_{\rm stopped}&\lesssim (\eta^2/J)\E_+M,\\
 {\rm KL}_{\rm fixed}(n)&\lesssim \eta^2 n/(J\log J).
\end{align*}
Here $\E_+$ denotes expectation under the mixture with larger mean magnitude. The first inequality must charge the \emph{expected} number of observations. A bound in terms of the maximum possible length of each stream would charge the same budget many times when an algorithm selectively revisits a few items.

To see where this distinction enters, let $P_0$ be the law of a fair sign stream and $P_j$ the law at hidden magnitude $a_j$. At the geometric depths $n_j=1/(4a_j^2)$ we show
\[
 \sum_j n_j P_j(M\ge n_j)\lesssim \E_0 M.
\]
The left side uses a different law at each scale. Under a single law the bound would be a geometric sum. To change laws, we stop the likelihood at $M\wedge n_j$ and bound its squared deviation from one by a constant times $a_j^4\E_0(M\wedge n_j)^2$. Symmetry of the sign mixture gives the fourth power. This makes the correction summable and controls how much information can be obtained by screening many streams and keeping only a few.

A fixed-depth stream faces a sharper obstruction. To resolve a component with mass of order $1/J$ against a background of ties, its likelihood has to grow on the scale of $J$. The resulting cutoff is $n a_j^2\asymp\log J$. The extra logarithm survives summing the information of arbitrarily many unequal, preassigned depths. Finally, varying the fraction of active blocks with the same public table forces the plan to cover the additional physical depths between $U$ and $A$. \Cref{app:info,app:lower} prove these statements.

\paragraph{A boundary case.}
Exact ties alone do not force this difficulty. Suppose the fraction of items with $0<|p_i-q_i|\le t$ is at most $M t^\beta$ for all $0<t\le1$, with fixed $M\ge1$ and $\beta>0$. A preplanned multilevel estimate then uses $O_{M,\beta}(\eps^{-2})$ calls, allowing any mass at zero (\cref{app:margin}). The construction separates the cost of many unresolved \emph{nonzero} gaps from the bias of an estimator evaluated at exact ties.

\section{How much of the bank should we visit?}\label{sec:broad}
Return to a budget of $B$ pairs, or $2B$ model calls. At $B=65{,}536$ and $\rho=1$, the short pilot samples only 256 positions. On a 500-question bank, the expected number of distinct questions is $500[1-(499/500)^{256}]\approx201$. Can we visit every question in this example and retain the rare-flip guarantee of \cref{th:two}?

\paragraph{The cost of a short pilot.}
Write $F$ for its flag count. Since every flag contributes at most $1/m$, any refinement of its direction scores within $[0,1]$ still satisfies
\begin{equation}\label{eq:floor}
 \E(\widehat R-R)^2\ge \E(R-F/m)_+^2,
 \qquad F\sim{\rm Bin}(m,\alpha).
\end{equation}
The right side depends only on the first batch. Even with perfect information about each flagged item, the variance of an unprojected short pilot includes the term
\[
 \frac{\alpha(1-\alpha)}{m}\left(\frac{R}{\alpha}\right)^2
\]
for $\alpha>0$. This follows by conditioning on $F$. The two expressions suggest changing which items enter the pilot before investing in more precise follow-up.

\paragraph{A broad pilot.}
Select $M=\min(N,\lfloor B/2\rfloor)$ distinct items uniformly. Give each $m$ pairs, targeting three quarters of the budget overall and leaving at least $M$ pairs for follow-up. Let $H_n$ count old-only successes among $n$ pairs on an item. Revisit items with $H_m>0$, except those with $H_m=m$ when $m\ge2$. Split the remaining pairs evenly over eligible items, subsampling them uniformly if their count exceeds $\lceil8\sqrt{B\rho}\rceil$. This cap buys enough depth to resolve rare disagreements. \Cref{app:broad} specifies rounding and weights.

\paragraph{Reusing the first batch.}
Let $d_n$ be the empirical old-minus-new difference in pass rates at depth $n$, with estimated standard error $\hat\sigma_n$. To adjust the upward bias of the hinge near ties, use
\[
 g_n=(d_n)_+-\hat\sigma_n\phi(t)+|d_n|\Phi(-t),
 \qquad t=|d_n|/\hat\sigma_n,
\]
where $\phi,\Phi$ are the standard normal density and CDF. Use the hinge alone for $n=1$ or zero estimated variance. Set $g_n=0$ if $H_n=0$. If $H_n=n$, the score is one. At a fixed potential depth, the first $m$ pairs form a uniform subset conditional on the pooled table. The probabilities of stopping at zero and one are
\[
 \pi_0=\frac{\binom{n-H_n}{m}}{\binom nm},\quad
 \pi_1=\I\{m>1\}\frac{\binom{H_n}{m}}{\binom nm}.
\]
For items we revisit, replace $g_n$ by the corrected score
\begin{equation}\label{eq:cont}
 \psi_n=\frac{g_n-\pi_1}{1-\pi_0-\pi_1}.
\end{equation}
With one old-only success in the pooled sample, its chance of appearing in the pilot is $m/n$. Weighting it by $n/m$ compensates for stopping at zero. For any fixed potential depth, averaging the stopping and continuation scores conditional on the pooled table recovers $g_n$. This identity alone gives no guarantee at a data-dependent depth or for the bias of $g_n$.

Write $\mathcal I$ for the initial sample, $F$ for the number eligible and $\mathcal S$ for the $s$ chosen for follow-up. The final estimate is
\[
 \frac{1}{M}\left[
 \sum_{i\in\mathcal I} g_{i,m}+
 \frac Fs\sum_{i\in\mathcal S}(\psi_{i,n_i}-g_{i,m})\right],
\]
omitting the second sum if $F=0$. When all eligible items are revisited, each continuation score simply replaces its pilot score. Otherwise $F/s$ accounts for the random subsample.

\begin{theorem}[Broad pilot]\label{th:broad}
For $B\ge2$ and $B\rho\ge1$, the two-batch rule in \cref{app:broad} satisfies
\[
 \E(\widehat R-R)^2\le C\rho^2/\sqrt{B\rho}.
\]
Fix the bank and $\rho>0$. Let $\gamma$ be the fraction of items with $0<a_i<1$. If one such item has $p_i\ge q_i$ and nonzero score variance for at least one model, then as $B\to\infty$,
\begin{equation}\label{eq:limit}
 \frac{\mathrm{RMSE}_{\rm broad}}{\mathrm{RMSE}_{\rm balanced}}
 \longrightarrow \left(\frac34+\frac{1}{4\gamma}\right)^{-1/2}.
\end{equation}
Balanced sampling splits the entire budget as evenly as possible and adjusts the hinge using the two success counts alone (\cref{app:broad}).
\end{theorem}

The first bound gives the optimal order $1/\rho$ for fixed $\tau$ by Markov's inequality. The proof controls all candidate follow-up depths jointly, since conditioning on the chosen depth could bias the pilot. The second result has a simple interpretation. Eventually, only the fraction $\gamma$ needs follow-up. These items share the last quarter of the budget, and their effective sample size increases by the reciprocal of the squared ratio in \eqref{eq:limit}. If all old-only probabilities are interior, the limiting advantage vanishes. At finite budgets, even a small positive probability may produce no flags.

\begin{figure*}[t]
\centering
\includegraphics[width=.97\textwidth]{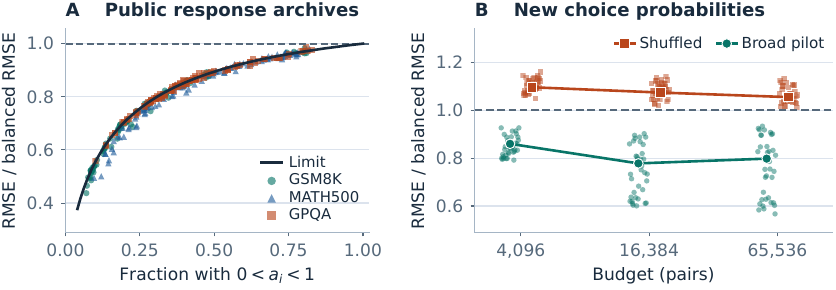}
\caption{\textbf{Where does the gain over balanced sampling come from?} \textbf{A.} At $65{,}536$ pairs the curve predicts the corrected pilot's RMSE ratio from \eqref{eq:limit} without fitting. \textbf{B.} A fixed schedule shuffles the pilot's depths across questions and uses ordinary scoring on fresh answers. This preserves the distribution of depths while changing both assignment and scoring. Points represent model comparisons, solid lines in B give ratios of means and dashes mark parity.}\label{fig:cover}
\end{figure*}

\section{Evidence from model evaluations}\label{sec:data}
We report root mean squared error (RMSE) in percentage points unless stated otherwise. We distinguish replay of recorded scores from audits of newly generated answers (\cref{app:emp,app:responses}).

\subsection{How much does a flip overstate loss?}

\begin{table}[t]
\caption{Loss bounds in percentage points. $Q$ is Qwen2.5-3B-Instruct and $T$ is its ToMAP variant. Flips are observed old-only successes. Brackets give simultaneous bounds on $R$ and the final column a lower bound on $\alpha-R$, with joint coverage at least 95\%.}\label{tab:audit}
\centering\small
\begin{tabular}{@{}llrrr@{}}
\toprule
Bank & Change & Flips & $R$ & Excess\\
\midrule
EmoBench & $Q\to T$ & 10.33 & $[0.127, 5.68]$ & 4.66 \\
EmoBench & $T\to Q$ & 9.98 & $[0.106, 5.32]$ & 4.66 \\
ToMBench & $Q\to T$ & 11.27 & $[0.000, 5.30]$ & 5.97 \\
ToMBench & $T\to Q$ & 11.71 & $[0.177, 5.74]$ & 5.97 \\
\bottomrule
\end{tabular}
\end{table}

We draw 24 free-text answers per model on each of 600 EmoBench and 598 ToMBench items \citep{emo,tom,qwen,tomap}. For each direction we retest the 64 largest apparent drops with 64 fresh answers per model, giving \resCount{} completions in total.

For empirical flip rates $\hat a,\hat b$, convexity gives $R\le\E\avg(\hat a-\hat b)_+$ and concavity gives $\alpha-R\ge\E\avg\min(\hat a,\hat b)$. The signed drop on the selected items, estimated independently and weighted by their share of the bank, gives a lower bound on $R$ in expectation. Bounded differences give simultaneous coverage (\cref{app:emp}).

The selected items on EmoBench illustrate why independent retests matter. For $Q\to T$ their estimated drop shrinks from \resHigh{} to \resRecheck{} points on retest. The bank-wide intervals for $R$ remain wide. The strongest evidence concerns how much the flip rate overstates the loss (\cref{tab:audit}).

\subsection{Which items should we revisit?}
\begin{table}[t]
\caption{Mean RMSE in percentage points for two complete designs at known item probabilities. Balanced spreads all pairs evenly and uses the ordinary Gaussian adjustment. The broad pilot uses the correction in \eqref{eq:cont}. Wins count banks with lower error for the corrected pilot.}\label{tab:budgets}
\centering\small
\begin{tabular}{@{}lrrrr@{}}
\toprule
Banks & Pairs & Balanced & Corrected & Wins\\
\midrule
Archive & 4,096 & 0.3528 & 0.2988 & 354/358 \\
 & 16,384 & 0.1705 & 0.1432 & 358/358 \\
 & 65,536 & 0.0846 & 0.0719 & 358/358 \\
New & 4,096 & 0.2704 & 0.2325 & 36/36 \\
 & 16,384 & 0.1344 & 0.1045 & 36/36 \\
 & 65,536 & 0.0670 & 0.0535 & 36/36 \\
\bottomrule
\end{tabular}
\end{table}

\paragraph{Comparing complete designs.}
To measure error against an exact $R$, we simulate independent answers from fixed item probabilities and supply $\rho=1$. We chose the pilot fraction on \resNpan{} ordered model comparisons (Archive), including 330 from \citet{routing}. We then collected choice probabilities for four models on 512 questions each from Social IQa, CPsyExam and MMLU-Pro \citep{social,cpsy,mmlu}. Conditioning on a valid letter gives 12 ordered pairs per task (New). Balanced risk is exact. For the pilot we run \resMonte{} trials per setting. RMSEs are averaged over model pairs and budgets, which share items and models.

Even perfect information about the direction of each flagged item barely helps the short pilot on Archive (\cref{app:ideal}). The corrected broad pilot reduces mean RMSE relative to balanced sampling by \resArchiveImprovement\% on Archive and \resNewImprovement\% on New (\cref{tab:budgets}). Shuffling depths across questions and using ordinary scoring erases the gain (\cref{fig:cover}B). Which change matters?

\paragraph{Holding the score fixed.}
Use $g_n$ even on revisited items. Among 491 fixed schedules with up to eight depth groups, validation on other tasks always selects balanced sampling. The broad allocation beats this plan in \resPlanWinsNew/\resPlanCellsNew{} new and \resPlanWinsOld/\resPlanCellsOld{} public comparisons across budgets (\cref{app:plans}).

\paragraph{Holding the allocation fixed.}
With the broad allocation, replacing $g_n$ by \eqref{eq:cont} on continuation improves RMSE in only \resWeakWin/\resNewCells{} new comparisons. The clearest gain comes from allocation. At the largest budget, tuned early stopping beats the corrected pilot on \resStopWinsNew/36 new banks.

\paragraph{When does allocation help?}
The gains are largest when many items never need follow-up (\cref{fig:cover}A). Some zeros may reflect limited repetitions. Adding $1/2$ or $1$ to each success and failure count on the response archives makes $\gamma=1$ and reduces the gain at the largest budget to \resSmoothHalf\% or \resSmoothOne\% (\cref{tab:smooth}). Flips are common on the new banks (mean $\alpha$ of \resAlphaMean\%). We examine rare flips in \cref{sec:trigger}.

\begin{table}[t]
\caption{Free responses. Mean RMSE in percentage points against independent estimates from 192 answers per item and model. Bold marks the lowest error with $g_n$. Both broad pilot rows use the same responses within a study.}\label{tab:live}
\centering\small
\begin{tabular}{@{}lrr@{}}
\toprule
Design & Study I & Study II\\
\midrule
\multicolumn{3}{@{}l}{\emph{Different allocations with the same score $g_n$}}\\
Balanced & 1.746 & 1.497 \\
Neyman & 1.022 & 1.144 \\
Directional & 0.858 & \textbf{1.007} \\
Broad pilot & 1.266 & 1.233 \\
Early stopping & \textbf{0.839} & 1.011 \\
\midrule
\multicolumn{3}{@{}l}{\emph{Alternative scoring rules}}\\
Balanced, ordinary & 1.703 & 1.467 \\
Balanced, shrinkage & 1.208 & 1.440 \\
Broad pilot, \eqref{eq:cont} & 1.407 & 1.328 \\
\bottomrule
\end{tabular}
\end{table}

\subsection{Do the gains survive free generation?}
Study I compares $Q$ and $T$ in both directions on 64 items each from EmoBench, ToMBench and GSM8K. Study II uses 48 new items per task, replaces ToMBench with SimpleToM and adds a 7B model. Each rule sees only the answers it requests, with an average budget of 8 or 16 pairs per item. Independent reference estimates are noisy proxies for $R$ (\cref{app:responses}).

With $g_n$ fixed, the broad pilot improves on balanced sampling in \resLiveWinsI/12 and \resLiveWinsII/24 comparisons (\cref{tab:live}). The advantage persists with either half of the reference sample (\cref{tab:sensitivitylive}).

Two controls do even better. Early stopping retires unpromising items over several batches. Directional targets high variance and a likely drop. Correcting for selection on the broad allocation raises mean RMSE in both studies. When does it help?

\begin{figure}[t]
\centering
\includegraphics[width=.97\linewidth]{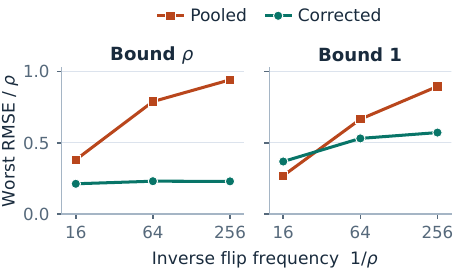}
\caption{\textbf{Same retests, different scores.} Each point gives the larger RMSE over two banks with the same paired table, one with $R=0$, the other with $R=\rho$. Set $B=8N$ and $B\rho=4{,}096$. Within each panel the two rules use identical responses. The left panel supplies the tight bound, the right supplies the default bound of one.}\label{fig:dilute}
\end{figure}

\subsection{When the trigger carries the evidence}\label{sec:trigger}
In \cref{fig:same}B, replace each $1/4$ gap by $2\rho$ while keeping the endpoints at zero and one fixed. Half the items lose $2\rho$, so $R=\rho$. At eight pairs per item on average, only an order-$\rho$ fraction show an old-only success in the pilot. Retested items get order $1/\rho$ or more new pairs. Their pooled scores tend to zero. Unflagged items already score zero. As $\rho\to0$ and $N\rho\to\infty$, both pooling under the broad allocation and the four-batch stopping rule of Study II recover a vanishing fraction of $R$. With the supplied bound $\rho$, the corrected pilot recovers a fraction tending to one (\cref{prop:dilution}).

Pair this bank with a tied bank that has the same aggregate table. At $\rho=1/256$ and $B\rho=4{,}096$, scoring the same observations with the correction reduces the larger RMSE from $\resGivenpooled\rho$ to $\resGivencorrected\rho$ (\cref{fig:dilute}). The gain shrinks with the default bound of one. At smaller budgets with more frequent flips, pooling can win (\cref{tab:allactive}).

\paragraph{Breadth or depth?}
On a wider family with a common paired table, the corrected pilot beats balanced sampling in all \resHardN{} settings at $B\rho=2{,}048$. At the lowest flip rate, the short pilot has a smaller worst-case 75th percentile of absolute error (\cref{tab:rarecontrol}). Our high-precision sequential implementation exhausts the largest archive budget early in \resAbort\% of runs (\cref{tab:methods}).

\section{Related work}
\paragraph{Regression and selection.}
\Citet{shen} measure cumulative decline across checkpoints. Item-level tests and API migration studies ask where changes occur \citep{cac,migration}. We measure their total magnitude without classifying each item. For two models the product premium of \citet{routing} equals $\alpha-R$, linking the target to bias in estimating per-item maxima \citep{fowler}. Budget allocation methods for estimating mean performance \citep{cheng,spec,liuactive} motivate our variance-based controls. The hinge makes even the sign of a local gap relevant here.

\paragraph{Many means.}
The identity $2R=\avg|p-q|+\avg(p-q)$ connects our task to absolute change with fixed replication \citep{vk}. Query access also arises in distribution testing \citep{levi}, infinite-arm estimation \citep{wang}, expected maxima under regularity conditions \citep{gg} and linear measurements \citep{meisami}. Our fixed schedules allow arbitrary depths and joint estimators.

\paragraph{Feedback.}
\Citet{lv} prove a logarithmic gain for the prevalence of positive coins separated from a threshold. A vanishing prevalence can coexist with frequent flips. Our loss weights each gap by its magnitude and permits arbitrarily small gaps. \citet[Appendix G]{lab} study the same loss over independent tasks. Their hard populations agree on the law of one pair. We keep the table identical on \emph{every realized bank} and vary rarity and bank size independently (\cref{app:prior}).

\section{Discussion}
At fixed precision relative to the flip bound, deciding once which questions to revisit matches the worst-case order of deciding after every answer. At a given budget, both allocation and scoring matter. Early stopping is a strong baseline when flips are common. When flips are rare, retain the pilot counts and account for selection. A credible bound on flip frequency helps choose retest depth.

The theory counts independent binary scores. Token cost, correlated answers and item metadata may change the design. The optimal two-batch rate at vanishing relative error remains open.

\section*{Impact Statement}
Counting every flip can exaggerate regressions. Averaging can also hide severe failures for a small group. Assess safety-critical items and affected groups separately.

\section*{AI Disclosure Statement}
We used generative AI to help formulate the problem, develop sampling designs, estimators and proofs, review prior work, implement and analyze experiments, prepare figures, and draft and revise the paper. We computed risks for balanced sampling using exact binomial sums, checked 24 settings with separate code, and replayed recorded scores.

\clearpage
\onecolumn
\appendix

\section{Proof of the one-round result}\label{app:fixed}
We use $\avg$ for averaging fixed numbers over items. In conditional calculations, expectations and probabilities refer to fresh observations on the indicated item. A term with $a=c=0$ contributes zero whenever the formula has $a$ in the numerator and a power of $c$ in the denominator.
\paragraph{Why fixed relative precision matters.}
On any bank with $R=\alpha=\rho$, the estimator of \cref{tab:alg} is at most $F/m$, where $F\sim\mathrm{Bin}(m,\rho)$. As $\tau\to0$ with $B\rho\to\infty$ and $B\rho=o(\tau^{-4})$ at fixed $\rho\le1/8$, the central limit theorem gives a failure probability of at least $1/2-o(1)$, since $\tau\sqrt{m\rho}\to0$.
\subsection{A bound at a supplied budget}
Let $B$ denote a pair budget and follow \cref{tab:alg}. On any flagged item, the number $K$ of disagreements in $r$ new pairs is binomial with parameters $(r,c)$. Conditional on $K>0$ the number of positive disagreements is binomial with parameters $(K,\theta)$. Thus $\E[(\hat\theta-\theta)^2\mid K]\le 1/(2(K+1))$, including the convention $\hat\theta=1/2$ for $K=0$. Integration of $(1-c+ct)^r$ over $t\in[0,1]$ gives $\E[1/(K+1)]\le1/((r+1)c)$. Since $f$ is 4-Lipschitz, replacing the exact directions by estimates costs in conditional expected absolute error at most
\[
 \frac{\sqrt{8}}{m\sqrt{B-m}}\sum_{j\ {\rm flagged}}\frac{\sqrt F}{\sqrt{c_j}} .
\]
Here $r+1\ge (B-m)/F$ if $F>0$. Conditional on the ID and flag at a particular pilot position, the remaining flag count has the independent $\mathrm{Bin}(m-1,\alpha)$ law. Jensen's inequality and $\avg(a/\sqrt c)\le\sqrt\rho$ bound the displayed expectation by $\sqrt{8\rho(1+m\rho)/(B-m)}$. The ideal average has variance at most $\rho/m$ by independence and boundedness. Projection cannot increase the error, proving \eqref{eq:finite}. For $x=B\rho\ge4$, $m\ge\sqrt{x}/(2\rho)$, $B-m\ge B/2$ and $1+m\rho\le 3\sqrt x/2$. The resulting bound is $(\sqrt{2}+\sqrt{24})\rho x^{-1/4}\le 7\rho x^{-1/4}$. A choice $x\ge(28/\tau)^4$ therefore suffices. The budget in individual calls is $2B$.

\subsection{A preplanned estimator using arrival times}
We give a direct construction valid for the whole range $0<\tau<1/2$. Set $k=\lceil64/\tau^2\rceil$ and $n_0=\lceil1/(N\rho)\rceil$. Double the depth through the first $n_\ell\ge 4k/(\tau\rho)$, with $n_{-1}=0$. At level $j$ choose $m_j=\lceil C_\tau/(\rho n_j)\rceil$ independent uniform IDs with replacement. For each ID schedule two independent groups of $n_j$ pairs. Estimate $a$ by the frequency $\hat a$ in the first group. In the second let $H$ be the time of the $k$th disagreement and $\hat\theta$ the old-only fraction among the first $k$ disagreements. Score
\[
                \hat a f(\hat\theta)\I\{n_{j-1}<H\le n_j\}.
\]
The score is zero if the group ends before $H$. Sum the level means. All pairs are charged even if $H$ arrives early.

On an infinite stream with $c>0$, $H$ is independent of the directions and $\E H=k/c$. The depth bins partition $\{H\le n_\ell\}$. By Lipschitz continuity, the standard deviation bound $1/(2\sqrt k)$ for $\hat\theta$, and Markov's inequality, the absolute bias is at most $2\rho/\sqrt k+k/n_\ell\le\tau\rho/2$. The conditional second moment on a level is at most $(a^2+a/n_j)\Prb(n_{j-1}<H\le n_j)$. The bin containing $H$ has upper endpoint at most $n_0+2H$, and $n_0a\le2$ since $a\le\min\{1,N\rho\}$. Summing these moments weighted by $n_j$ therefore gives at most
\[
 a+a^2(n_0+2k/c)\le a(3+2k).
\]
Independence across groups gives variance at most $\rho^2(3+2k)/C_\tau$. Taking $C_\tau=16(3+2k)/\tau^2$ suffices by Chebyshev. The depth ratio is $O_\tau(\min\{N,1/\rho\})$ and the total cost is $4\sum_j n_jm_j=O_\tau((1+\log\min\{N,1/\rho\})/\rho)$.

\subsection{A common table for every activity scale}
Let $B_8=\lfloor N/8\rfloor$. Start with $m=B_8$ and successively replace $m$ by $\lfloor m/2\rfloor$ as long as $m\ge1$ and $w=8m/N\ge4\rho$. The initial fraction is at least $1/2$, so there are $J\asymp1+\log\min\{N,1/\rho\}$ choices. At each scale set
\[
 u=\tfrac12(1-\sqrt{1-4\rho/w}),\quad s=2u,\quad h=s(1-u).
\]
Then $2\rho\le ws=2\rho/(1-u)\le4\rho$. Successive $s$ values grow at least twofold because $w$ at least halves.

Use $m$ active blocks of eight as in \cref{sec:two}, independently permuting the assignment of the four low items under $H_1$. Complement both probabilities to obtain their four high counterparts. Each of the $B_8-m$ inactive blocks has four deterministic $(0,0)$ and four deterministic $(1,1)$ items. Leftovers are $(0,0)$. Randomly permute all $N$ labels. On the active part the marginal averages are both $1/2$ and both off-diagonals are $u(1-u)$, because exactly half of the active items under $H_1$ have $a=h$ and the other half have $b=h$. Every realized bank therefore has the exact table
\[
 (P_{00},P_{01},P_{10},P_{11})=(1-4B_8/N-\rho,\rho,\rho,4B_8/N-\rho).
\]
The two values of $R$ are $0$ and $\rho$. An estimator satisfying \eqref{eq:risk} induces, by thresholding at $\rho/2$, a test with both errors at most $1/4$. At every scale, total variation of the two transcript laws including algorithmic randomness must be at least $1/2$.

\paragraph{Coupling a fixed plan.}
Condition on the plan's random seed. For purposes of bounding total variation we may expose the active positions, the low/high pairing and all gates after the plan is fixed. We do not expose the permutation of the two nonzero-arm directions under $H_1$. Each active call independently opens a gate with probability $s$. Closed gates emit zero on low items. Open gates emit a fair bit under $H_0$, and a bit with mean $1-u$ on the nonzero arm or zero on the other arm under $H_1$. High items complement the outputs. These simulations reproduce all responses conditional on the bank.

In a block with a single open gate, the low bit has marginal means $1/2$ and $(1-u)/2$ under the two hypotheses. The conditional total variation is $u/2$. Blocks are independent conditional on the exposed variables. By a union bound on coupling failures the total single-opening contribution is at most $(u/2)wsT\le 2\rho uT$ in expectation.

A block with $n$ scheduled calls has probability at most $\min\{1,(sn)^2\}$ of two or more openings. With $n_i$ calls per ID and $D$ any block of size eight,
\[
 \min\{1,(s\textstyle\sum_{i\in D}n_i)^2\}
 \le 8\sum_{i\in D}\min\{1,(sn_i)^2\}.
\]
This follows immediately if any $sn_i>1$ and otherwise from Cauchy--Schwarz. Averaging over the random assignment of activity gives an upper bound $8w\sum_i\min\{1,(sn_i)^2\}$, which implies \eqref{eq:tent}. For each $n_i>0$ the sum of $\min\{sn_i,1/(sn_i)\}$ over scales is at most four by geometric summation. Also $\sum_s u\le1$. The distribution of the plan is identical across scales, including when $P$ is supplied. Summing first for each seed and then averaging yields
\[
                       J/2\le (2+32\cdot4)\rho T .
\]
For the unrestricted lower bound use just the first scale. Couple runs until any active gate opens. Even with feedback the probability of this event before $T$ calls is at most $sT\le8\rho T$. This proves \cref{th:two}.

\section{Information in a stream of signs}\label{app:info}
This section establishes the single-stream inequalities behind \cref{th:joint}. We separate likelihood calculations from the construction of finite banks. Write $C,c_0,c_1,\ldots$ for positive absolute constants that may change between displays. All logarithms without a base are natural.

\subsection{Two multiscale priors}
Take a dyadic $0<g\le1$ and $\eta>0$ with $g/\eta$ sufficiently large. Define, for $1\le j\le J$,
\[
 J=\left\lfloor\tfrac12\log_2(g/\eta)\right\rfloor,\quad
 a_j=g2^{-j-1},\quad n_j=g^{-2}4^j,\quad
 w_j=\frac{1}{2J},\quad u_j=\frac{10\eta}{J a_j}.
\]
Here $a_j$ denotes a magnitude in the sign experiment. We have $n_j a_j^2=1/4$, and $u_j/w_j\le40\sqrt{\eta/g}\le1/2$. Prior $\pi_\pm$ assigns mass $w_j\pm u_j$ to magnitude $a_j$ with a fair random sign, and the remaining mass to $z=0$. Both have null mass at least $1/4$. Their expectations of $|z|$ differ by $2\sum_j a_j u_j=20\eta$. Conditional on $z$, observations $X_i\in\{-1,1\}$ are independent with mean $z$.

\begin{lemma}[Information under stopping and fixed depth]\label{lem:stream}
Let $M$ be a bounded stopping time for a sign stream, possibly with independent side randomness. Write $P_\pm^M$ for the laws of its stopped record under $\pi_\pm$. Then
\begin{align}
 \KL(P_+^M\Vert P_-^M)&\le C\frac{\eta^2}{J}\E_+ M,\label{eq:stop}\\
 D(n):=\KL(P_+^n\Vert P_-^n)&\le C\frac{\eta^2 n}{J\log J}\qquad (n\text{ fixed}).\label{eq:det}
\end{align}
Moreover $D(0)=D(1)=0$, and for $g=1$, $\sup_n D(n)\le C\eta^2 4^J/J$.
\end{lemma}

\begin{proof}
Under the null $P_0$ all signs are fair. Write $P_j$ for the law at magnitude $a_j$ with its sign hidden, and put
\[
 L_j(n)=\tfrac12\left(\prod_{i\le n}(1+a_jX_i)+\prod_{i\le n}(1-a_jX_i)\right),\qquad U_j(n)=L_j(n)-1.
\]
The density of the stopped record under $P_j$ relative to the stopped null is $L_j(M)$. Independent side randomness can be included in the record. Set $M_j=M\wedge n_j$.

\paragraph{A stopped second moment.}
We first prove
\begin{equation}\label{eq:stopped2}
              \E_0 U_j(M_j)^2\le C a_j^4\E_0 M_j^2 .
\end{equation}
Let $e_r(n)$ be the elementary symmetric polynomial of degree $r$ in the first $n$ signs, with $e_0=1$. Only even degrees occur in $L_j$. The increments of $e_r$ are $X_i e_{r-1}(i-1)$, so the stopped martingale isometry gives, for $r\ge3$,
\[
 \E_0 e_r(M_j)^2
 =\sum_{i\le n_j}\E_0[\I\{M_j\ge i\}e_{r-1}(i-1)^2]
 \le n_j\E_0 e_{r-1}(M_j)^2.
\]
Indeed the process stopped at $(i-1)\wedge M_j$ is the conditional expectation of its stopped terminal value. For degree two, $e_2(M_j)=(S_{M_j}^2-M_j)/2$, where $S_n=\sum_{i\le n}X_i$. To bound the fourth moment, expand the fourth power across increments and take conditional expectations. This gives
\[
 \E_0 S_{M_j}^4
 \le \E_0 M_j +6(\E_0 M_j^2)^{1/2}
              (\E_0\max_{k\le M_j}|S_k|^4)^{1/2}.
\]
Doob's $L^4$ inequality and $\E_0 M_j\le\E_0 M_j^2$ imply $\E_0 S_{M_j}^4\le C\E_0 M_j^2$. Apply the triangle inequality in $L^2$ to the even-degree expansion starting at degree two. The remaining terms are bounded by a geometric series since $a_j\sqrt{n_j}=1/2$. This proves \eqref{eq:stopped2}.

\paragraph{Selection of long streams.}
The depths are geometric, so $\sum_j (M\wedge n_j)^2/n_j\le C M$ and $\sum_{j:n_j\le M}n_j\le C M$ pathwise. Consequently
\begin{equation}\label{eq:sum0}
 \sum_j n_j\E_0 U_j(M_j)^2+\sum_j n_j P_0(M\ge n_j)\le C\E_0 M .
\end{equation}
The event $\{M\ge n_j\}$ is observable at $M_j$. Changing measure there gives
\[
 P_j(M\ge n_j)\le P_0(M\ge n_j)
      +\sqrt{P_0(M\ge n_j)\E_0 U_j(M_j)^2}.
\]
Summing with weights $n_j$ and using Cauchy--Schwarz in \eqref{eq:sum0} shows that $\sum_j n_j P_j(M\ge n_j)\le C\E_0 M$. This step accounts for the fact that the algorithm may preferentially continue promising streams.

\paragraph{Divergence of stopped mixtures.}
Let $p_+,p_-$ be the stopped densities relative to $P_0$. Both dominate $c_0(1+\sum_j w_j L_j(M))$ and their difference is $2\sum_j u_j U_j(M)$. We bound KL by $\E_0[(p_+-p_-)^2/p_-]$. Split the difference on each path according to $M<n_j$ or $M\ge n_j$, using $(x+y)^2\le2(x^2+y^2)$. The first contribution is at most
\[
 CJ\sum_j u_j^2 \E_0 U_j(M_j)^2\le C(\eta^2/J)\E_0 M
\]
by \eqref{eq:sum0} and $a_j^{-2}=4n_j$. For the second part use Cauchy--Schwarz with weights $w_j(1+L_j(M))$, whose sum is at most a constant times $p_-$. Since $(x-1)^2/(1+x)\le1+x$ for $x\ge0$, the result is at most
\[
 C\sum_j\frac{u_j^2}{w_j}\left(P_0(M\ge n_j)+P_j(M\ge n_j)\right)
 \le C(\eta^2/J)\E_0 M.
\]
The plus prior gives the null a fixed positive mass, so $\E_0 M\le4\E_+M$. This proves \eqref{eq:stop}.

\paragraph{Fixed depth.}
At a deterministic $n>0$ split instead at $n a_j^2=(\log J)/4$. The weighted Cauchy--Schwarz argument on the larger side gives at most
\[
 C\sum_{j:n a_j^2\ge(\log J)/4}u_j^2/w_j
 \le C n\eta^2/(J\log J)
\]
by geometric spacing. For smaller magnitudes the exact fixed-depth second moment satisfies
\[
 \E_0 U_j(n)^2=\tfrac12[(1+a_j^2)^n+(1-a_j^2)^n]-1
                \le\cosh(n a_j^2)-1 .
\]
Its square root is at most $C n a_j^2 J^{1/8}$. Using the constant lower bound on $p_-$, the triangle inequality and a geometric sum, this part contributes at most
\[
 C\left(\frac{\eta}{J}n J^{1/8}
 \sum_{j:n a_j^2<(\log J)/4}a_j\right)^2
 \le C\eta^2 n(\log J)J^{1/4}/J^2
 \le C'\eta^2n/(J\log J).
\]
This proves \eqref{eq:det}. Symmetry gives the zero divergences. Revealing the latent category bounds divergence at any depth by $C\sum_j u_j^2/w_j$, since the null perturbation is bounded by the same expression after squaring. For $g=1$ this sum is at most $C\eta^2 4^J/J$.
\end{proof}

\subsection{Interleaving streams}
Suppose the hidden parameters of a fixed number of streams are independent under each prior. Conditional on the algorithm's seed, every action is determined by the previous transcript. Integrating the likelihood over the product prior therefore factors the transcript likelihood ratio into one stopped likelihood ratio per stream. To bound the plus expectation of its logarithm, consider a single summand and fix the seed and all \emph{other} potential streams under the plus prior. Its local sample count is a bounded stopping time in its own stream. Indeed one can simulate until the next local query or termination using the local prefix and those fixed other streams. Apply \eqref{eq:stop} to this summand and integrate out the conditioning. Summing yields $C(\eta^2/J)$ times the expected total number of signs. The conditioning is used to compute an expectation under the plus prior. Revealing all other potential streams in the transcript divergence would be a different experiment.

\section{Lower bounds for the joint rates}\label{app:lower}
For $N\ge8$ put $b_0=2\lfloor N/8\rfloor$, $r=\min\{\rho,1/8\}$ and $\eta=\eps/r$. Then $\rho/8\le r\le\rho$, so $U'=\eta^{-2}$ and $A'=U'/r$ differ from $U$ and $A$ respectively by at most absolute factors. Choose the absolute threshold $\tau_0$ small enough that $\eta\le8\tau_0$ meets the conditions below.

\subsection{Embedding the sign experiment without changing the table}
Use $b_0$ blocks of four items, with leftover items fixed at $(0,0)$. Let $m$ blocks be active, chosen uniformly without replacement, and let $w=4m/N\ge4r$. Choose the smaller root $u$ of $wu(1-u)=r$. Each active block has low items $(u(1+z),u)$ and $(u(1-z),u)$ and their two high complements. The $z$ values are independent draws across active blocks. Inactive blocks have two deterministic low ties and two deterministic high ties. This construction is valid for $|z|\le1$ because $u\le1/2$.

For every realization the two marginal success probabilities are $2b_0/N$ each. On a low pair the average of $p(1-q)$ is $u(1-u)$, and complementing both probabilities exchanges the two off-diagonal entries. Thus $P_{10}=P_{01}=r$ exactly for every $m$ and every vector of latent signs. The block contributes $u|z|/2$ on average, so
\begin{equation}\label{eq:block}
 R=\frac{wu}{2m}\sum_{i=1}^m |z_i|,\qquad
                  \frac{r}{2}\le \frac{wu}{2}=\frac{r}{2(1-u)}\le r .
\end{equation}
A call in an active block can be simulated with an independent gate of probability $s=2u$. If closed, the low score is zero. If open, use one sign of mean $z$ for the first old arm and negate a fresh such sign for the second old arm, converting positive signs to successes. For a new arm use a fair bit. The high scores are the complements. Every open call may be charged one sign, discarding it if unnecessary. Thus all calls on all arms of a block share one latent parameter. The coupling does not restrict which arm the evaluator queries.

\paragraph{From estimation to testing.}
For a fixed $m$ use the largest dyadic $g\le\min\{1,\eta\sqrt m\}$. If $\min\{m,U'\}$ is sufficiently large, \cref{lem:stream} applies with $J\asymp 1+\log\min\{m,U'\}$. The two prior means of $R$ differ by at least $10\eps$ by \eqref{eq:block}. The magnitude is in $[0,g/4]$, so Hoeffding's inequality gives
\[
 \Prb_\pm\{|R-\E_\pm R|>\eps\}
 \le 2\exp(-32m\eta^2/g^2)\le 2e^{-32}.
\]
An estimator satisfying \eqref{eq:risk} on each fixed bank, followed by a threshold at the midpoint of the two prior means, makes error at most $1/4+2e^{-32}$ under each prior. Total variation, and hence KL by Pinsker's inequality, must be at least an absolute positive constant. This use of priors does not replace the finite-bank target by its prior expectation.

\subsection{The cost of resolving signed gaps}
First take $m=b_0$. The active fraction $w_0=4b_0/N$ is at least $1/2$, so $s\le8r$. In a sequential experiment the expected number of open gates is at most $sT$. Include the independent simulation randomness in the seed, and apply the interleaving argument of \cref{app:info} to the sign streams. This bounds the transcript KL by $C\eta^2 rT/J$. For a preplanned design, conditional on the plan and all gates the numbers of signs per block are fixed independently of the signs. Hence \eqref{eq:det} gives KL at most $C\eta^2 rT/(J\log J)$ after averaging. Since $b_0\asymp N$, the two lower bounds are $c_0 AL$ and $c_0 AL(1+\log L)$.

If $\min\{b_0,U'\}$ is bounded, it suffices for this step to take all $z=0$ versus all $z=8\eta$. The loss difference is at least $4\eps$ and each open sign contributes at most $C\eta^2$ to KL. For $N<8$ no table is promised. Take homogeneous items with $q=r/2$ and $p=r/2$ or $r/2+4\eps$. Both satisfy the constraint for small enough $\tau_0$. Per-call KL is $O(\eps^2/r)$ and both logarithmic counts are bounded. These arguments cover the small cases.

\subsection{The additional physical depths of a fixed schedule}
When $b_0\le U'$, $P_*=O(L)$ and the preceding bounds suffice. Otherwise set $J=\lfloor\tfrac12\log_2(1/\eta)\rfloor$, $H=4^{2J}$. For nonnegative integers $\ell$ satisfying
\[
 b_0 H^{-\ell}\ge\max\{U',rN\},
 \qquad\text{take}\qquad m_\ell=\lceil b_0 H^{-\ell}\rceil .
\]
The first scale qualifies. Each scale has $w\ge4r$ and uses $g=1$, so the same $J$ and priors apply. The gate probabilities increase by at least $H/2$ at each step, since $s=2r/(w(1-u))$ and $u$ increases. A block is active with probability $m_\ell/b_0=w/w_0\le8r/s$.

Fix the plan first. Then reveal the active set and the gates to the estimator for an upper bound on the available information. Conditional on the set, the latent variables are independent over active blocks. For a block with $n>0$ scheduled calls across all its IDs let $M\sim\mathrm{Bin}(n,s)$. Averaging over the active set gives expected block KL at most $(8r/s)\E D(M)$. Combining the three bounds in \cref{lem:stream} and using $\E[M\I\{M\ge2\}]\le(ns)^2$ gives
\[
 \frac{8r}{s}\E D(M)
 \le C\frac{n r\eta^2}{J\log J}\min\left\{1,ns,\frac{4^J\log J}{ns}\right\}.
\]
At fixed $n$ the minimum sums to an absolute constant over the scales. There are at most two central terms for sufficiently large $J$, since $H/2>4^J\log J$, and both tails are geometric. Crucially, the law of the preplanned list is common to every scale by \eqref{eq:block} and the table calculation. Sum the KL upper bounds over blocks and scales and average over that one plan distribution. Each scale separately requires a positive constant divergence. Their number is of order $1+\log(b_0/\max\{U',rN\})/J$, so
\[
 T\gtrsim A'\left[J+\log\frac{b_0}{\max\{U',rN\}}\right]\log J
        \asymp A P_*(1+\log L).
\]
For the last comparison $J\asymp1+\log U'$ and $b_0\asymp N$. Adding $\log U'$ to the second logarithm gives $\log\min\{b_0,(b_0/N)A'\}$. This finishes the lower bounds.

\section{Estimators attaining the joint rates}\label{app:upper}
A signed pair $Y$ takes values $+1,-1,0$ with probabilities $a,b,1-c$ respectively. If $c>0$, the sequence of signs after discarding zeros is iid with positive probability $\theta=a/c$ and mean $d=2\theta-1$. It is independent of the positions of the disagreements. Put $v=p-q=cd$ and $I=\I\{d>0\}$. At $c=0$ set $\theta=d=0$ and use zero scores. Throughout, estimates on different levels use independently sampled items with replacement and fresh independent streams. A classifier used at two levels has the same marginal law in both appearances, so expectations telescope. Coupling \emph{within} each increment is specified below. All costs in this section count pairs, which changes individual-call bounds by a factor of two.

\subsection{A sequential decision on a stream of disagreements}\label{app:class}
For a dyadic resolution $h\in(0,1]$ and a power of two $b_*\ge16$, start at $n=h^{-2}$ signs and double the prefix length up to $b_*h^{-2}$. Let $S_n$ be the sign sum. At each checkpoint apply these rules in order.
\begin{enumerate}
\item If $|S_n|<nh$, return zero.
\item If $|S_n|\ge nh+b_*/h$ or this is the last checkpoint, return $\operatorname{sign}(S_n)$.
\item Otherwise take the next prefix.
\end{enumerate}
Write $G_h$ for the indicator that the output is $+1$, $C_h$ for the number of signs used and $t=|d|/h$. The following estimates are conditional on the item.
\begin{align}
 t\le1/2:\quad& \Prb(G_h=1)\le C e^{-b_*/8}, &\E C_h&\le C h^{-2},\label{eq:small}\\
 t\ge2:\quad& \Prb(G_h\ne I)\le C e^{-t^2/8},\label{eq:big}\\
 t\ge4:\quad& &\E C_h&\le C h^{-2}(1+b_*/t).\label{eq:cost}
\end{align}
For \eqref{eq:small}, at the final checkpoint Hoeffding gives the claimed bound with deviation at least $h/2$. An earlier acceptance requires deviation at least $h/2+b_*/(nh)$, with probability at most $2e^{-b_*/2}$ per checkpoint. The expected cost follows by summing the added prefix lengths weighted by the probability of continuing, at most $2e^{-nh^2/8}$. For \eqref{eq:big} a wrong decision requires deviation at least $|d|/2$ at some checkpoint. The sum of the tails over doubling prefixes is $O(e^{-t^2/8})$. For \eqref{eq:cost}, once $n\ge4b_*/(h|d|)$ the early acceptance boundary is at most $n|d|/2$. The remaining continuation probabilities are bounded by $2e^{-nd^2/8}$. Before then the total cost is at most a constant times $h^{-2}(1+b_*/t)$. Elsewhere the deterministic bound $b_*h^{-2}$ applies.

We need a stronger estimate when positives are scarce. If $\theta\le1/4$, acceptance of the positive sign requires a prefix of at least four signs with at least half positive. Indeed $h=1$ cannot accept early and the other starting lengths are at least four. For $n\ge16$ the probability of this event is bounded by
\[
 \binom{n}{2}\theta^2\Prb\{\mathrm{Bin}(n-2,\theta)\ge n/2-2\}
 \le C\theta^2 e^{-c_0 n}.
\]
Select two positive positions by a union bound, then use the binomial tail on the others. For $4\le n<16$ increase the constant. Summing over the checkpoints yields
\begin{equation}\label{eq:tiny}
               \Prb(G_h=1)\le C\theta^2\exp(-c_1/h^2).
\end{equation}

\subsection{Sequential design for a large bank, $N\ge U$}\label{app:large}
Take levels $h_j=2^{-j}$ from $j=0$ through $J=\lceil\log_2(C_0\rho/\eps)\rceil$, and let $b_*$ be the smallest power of two at least $32\log(J+2)$. Here $J+1\asymp L$. One replicate on level $j$ starts with an independent uniform ID and one pair. Return zero unless it is old-only. If triggered, evaluate $D_j=G_{h_j}-G_{h_{j-1}}$ using fresh disagreement streams, with the predecessor at $j=0$ identically zero. Return zero if $D_j=0$. Otherwise multiply $D_j$ by an independent average of $h_j^{-2}$ copies of the following variable $W$ on the same item.

Collect fresh pairs up to and including the next old-only success. Set $W$ to one minus the number of new-only successes before it. In disagreement time $W$ is two minus a geometric random variable of parameter $\theta$ on $\{1,2,\ldots\}$. On a triggered item $a>0$ almost surely, and
\[
 \E W=d/\theta,\qquad \Var W=(1-\theta)/\theta^2,\qquad
 \E[\text{pairs for }W]=1/a .
\]
Let $Z_j$ include the trigger. Conditional on an item, $\sum_j\E Z_j=a(d/\theta)\Prb(G_{h_J}=1)$ when $a>0$. Its target is $a(d/\theta)_+$. At $a=0$ both the target and the score vanish.

\paragraph{Bias and second moments.}
For $\theta\ge1/4$, the bias on the item is at most $C a h_J$ by \eqref{eq:big} and the direct bound for $|d|\le2h_J$. Moreover, writing $h=h_j$,
\[
 h^{-2}\E Z_j^2\le C a(1+d^2/h^2)\Prb(D_j\ne0).
\]
For $|d|/h\le1/2$ use \eqref{eq:small} for the two decisions and sum $O((J+1)e^{-b_*/8})$. For $|d|/h\ge4$ the two decisions differ with probability at most $C\exp(-d^2/(32h^2))$ by \eqref{eq:big}. The weighted sum converges on a doubling sequence, and there are only a constant number of intermediate levels. For $0<\theta<1/4$ apply \eqref{eq:tiny} at both resolutions. Its factor $\theta^2$ cancels the inverse square in the second moment of $W$ and $\sum_j h_j^{-2}e^{-c_1/h_j^2}$ is bounded. The same estimate bounds the residual bias by $Ca h_J$. Thus uniformly on each item,
\[
 \left|\sum_j\E Z_j-v_+\right|\le C a h_J,\qquad
 \sum_j h_j^{-2}\E Z_j^2\le C a .
\]

\paragraph{Budget.}
The expected cost of a disagreement sign is $1/c$ pairs. The trigger multiplies this by $a$, giving $a/c\le1$. For each $W$ it multiplies $1/a$ by $a$. By \eqref{eq:small} and \eqref{eq:cost} the sum of expected classifier costs in signs weighted by $h_j^2$ is $O(J+1+b_*)$. The intermediate band costs $O(b_*)$ and the large-gap tail sums geometrically after subtracting the constant per level. The previous resolution in an increment changes the bound by at most a constant factor. Including the pilot and the independent mean, the normalized cost is $O(J+1)$.

Average $\lceil C_2 A h_j^2\rceil$ independent replicates at each level and sum the level means. Rounding costs a constant factor since $A h_J^2\gtrsim1/\rho$. The bias is at most $C\rho h_J$, the variance at most $C\rho/(C_2 A)$ and the expected cost $O(AL)$. Choose $C_0$ for bias at most $\eps/2$ and then $C_2$ for failure probability at most $1/8$ about the mean at the remaining tolerance by Chebyshev. Terminate the entire procedure with output zero if it would exceed eight times a uniform upper bound on expected cost. Markov adds at most $1/8$ failure probability. This argument imposes a hard total budget even though waiting on a particular ID can take arbitrarily long.

\subsection{Estimation at a physical depth}\label{app:physical}
The small-bank sequential and all planned designs work with a pilot of $n$ pairs. Write $\lambda=nc$ and $\hat v_n$ for an independent mean of $n$ fresh signed pairs. For a binary classifier $F_n$ and $Z_n=(F_n-F_{n/2})\hat v_n$ we have, conditionally on each item,
\begin{align}
 |\E[F_n\hat v_n]-v_+|&\le |v|\Prb(F_n\ne I),\nonumber\\
 \Var(F_n\hat v_n)&\le(c/n)\Prb(F_n=1)+v^2\Prb(F_n\ne I),\label{eq:base}\\
 n\E Z_n^2&\le c(1+\lambda d^2)\Prb(F_n\ne F_{n/2}).\nonumber
\end{align}
These follow from independence, $\Var(Y)\le c$ and $\Var(F_n)\le\E(F_n-I)^2$. When the initial depth $n_0>1$, the initial estimate averages $F_{n_0}\hat v_{n_0}$ over all items with a constant number of independent replicates per item. Later levels use fresh uniform IDs. In this way the initial variance is a sum of within-item variances only.

\subsection{Sequential design for $N<U$}
Let $n_0$ be the largest power of two at most $A/N$ and $n_*$ the first power of two at least $C_0 A$. Double from $n_0$ through $n_*$, giving $O(L)$ depths. Choose $b_*$ as the smallest power of two above $C_1\log(L+2)$ for a sufficiently large constant $C_1$.

At depth $n$ draw $n$ pilot pairs and count $k\sim {\rm Bin}(n,c)$ disagreements. If $k<2$, set $F_n=0$. Otherwise use a fresh stream of disagreement signs for the classifier in \cref{app:class}, with $h=2^{-\lfloor\log_4 k\rfloor}$. Thus $k/4<h^{-2}\le k$. Take $F_n=1$ exactly when the classifier returns the positive sign. Collect fresh pairs until each required disagreement, with mean cost $1/c$ pairs per sign. The two classifiers for an increment may use independent streams here.

We record the bounds, justifying constants uniformly.\begin{itemize}
\item $\Prb(F_n=1)\le C\theta$. If $\theta<1/4$, the two-positive bound of \cref{app:class} is $C\theta^2 e^{-c_1 k}$ conditional on $k\ge2$. For larger $\theta$ the trivial bound suffices. For $\lambda<1$ this improves to $C\theta\lambda^2$ because $\Prb(k\ge2)\le\lambda^2/2$.
\item $\Prb(F_n\ne I)\le C\theta\exp(-c_2\lambda d^2)$. For $\lambda\ge4$, outside $k\in[\lambda/2,2\lambda]$ use the preceding conditional bound for $\theta<1/4$ and one otherwise. Binomial tails are $O(e^{-c_3\lambda})$. Inside this interval the normalized gap $|d|/h$ lies between $\sqrt\lambda |d|/\sqrt8$ and $\sqrt{2\lambda}|d|$. For $\lambda d^2\ge32$ use the large-gap bound, with the two-positive bound for tiny $\theta$. For bounded $\lambda d^2$, $\Prb(F_n\ne I)\le C\theta$ suffices.
\item For $\lambda\ge4,\ \lambda d^2\le1/8$, $\Prb(F_n=1)\le C\theta(e^{-b_*/8}+e^{-c_3\lambda})$. On the central count event use the small-gap bound. In this regime $\theta\ge1/4$.
\item These give $\sum_{n>n_0} n \E Z_n^2\le C a$. The range $\lambda<1$ sums geometrically, $[1,8]$ has boundedly many terms, and larger $\lambda$ with $\lambda d^2\le1/8$ cost $O(1+Le^{-b_*/8})$ after normalization by $a$. For the other levels the sum of $(1+\lambda d^2)e^{-c_4\lambda d^2}$ is bounded on a doubling sequence starting above $1/8$.
\item The sum over depths of expected pair cost divided by $n$ is $O(L+b_*)$ uniformly. For classifier cost use the deterministic cap of $b_*k$ signs when $k\ge2$. For $\lambda<1$ the normalized cost is at most $b_* \E[k\mathbf{1}_{k\ge2}]/\lambda\le b_*\lambda$. For $\lambda\ge1$ exceptional counts outside $[\lambda/2,2\lambda]$ cost $O(b_*e^{-c_5\lambda})$ by Cauchy--Schwarz and the binomial second moment. On central counts the expected normalized cost is $O(1)$ for $\lambda d^2\le1/8$, $O(b_*)$ for $1/8<\lambda d^2<128$, and $O(1+b_*/\sqrt{\lambda d^2})$ above that range, by the three classifier cost bounds. Summing gives the claim. Pilots, predecessor classifiers and independent means cost at most another constant factor.\end{itemize}

The initial variance is at most $Ca/n_0$ on each item by the displayed inequalities. At $n_*$ the bias on each item is at most $C a/\sqrt{n_* c}$, so the bank average is at most $C\sqrt{\rho/n_*}$ by Cauchy--Schwarz. Average a sufficiently large constant number of independent initial estimates on every ID. At later levels draw $\lceil C' A/n\rceil$ independent uniform IDs with replacement. The total variance is bounded by a small constant times $\rho/A=\eps^2$. The expected cost is $O(AL)$, since $N\asymp A/n_0$, with ceiling costs absorbed by the final depth. Truncate the entire run and apply Chebyshev as before.

\subsection{A preplanned design for every bank size}
In the remainder of this subsection use the threshold $\kappa =\lceil C_0\log(L+2)\rceil$ and the cap $K=\lceil C_1 \kappa  U\rceil$, with $C_1\ge8$. Let $n_0$ be the largest power of two at most $\max\{1,\kappa  A/N\}$ and $n_*$ the first power of two at least $C_2 \kappa  A$. The number of doubling depths is $O(P_*)$ since $n_*/n_0\lesssim\min\{N,\kappa A\}$ and $\log \kappa =O(P_*)$.

On a physical stream of $n$ independent pairs, take the first $k=\min(K,M_n)$ disagreement signs, with $M_n\sim\mathrm{Bin}(n,c)$. Set $F_n=1$ if $k\ge \kappa $ and the sum of those $k$ signs is at least $\sqrt{\kappa  k}$, and zero otherwise. Take $\kappa \ge16$. Prefixes for $n$ and $n/2$ share the same stream, so their decisions agree after the cap. All these observations can be obtained before any scores are read.

Here are bounds with universal constants, with $\lambda=nc,\ \ell=\min(\lambda,K)$. Given the number of disagreements, their signs are iid and independent of position. \begin{enumerate}
\item If $\lambda\le \kappa /2$, $\Prb(F_n=1)\le C\theta\,\lambda/\kappa $. Indeed, at least $\kappa /2$ positive signs are required.
\item For every $\lambda$, if $d>0$ and $\ell d^2\ge 8\kappa $, then $\Prb(F_n=0)\le C e^{-c_0\ell d^2}$. With probability at least $1-e^{-\lambda/8}$, $k\ge \ell/2$, and the threshold is then at most $kd/2$. For $d\le0$ the upper tail is at most $C\theta e^{-c_0\ell d^2}$. For the latter statement, conditional on any $k\ge \kappa $, a positive decision requires at least $k/2$ positive signs. If $\theta<1/4$, a union bound over a distinguished positive sign and a binomial tail give $C\theta e^{-c_0 k}$. If $\theta\ge1/4$, use Hoeffding. Average over $k$, bounding $\Prb(M_n<\lambda/2)$ by $e^{-\lambda/8}$.
\item When $d\le0$ or $0<d$ with $\lambda d^2\le \kappa /8$, $\Prb(F_n=1)\le C\theta e^{-c_0 \kappa }$. For $d\le0$ this follows from the same argument using threshold $\sqrt{\kappa k}$. Otherwise on $k\le \kappa /(4d^2)$ the mean is at most half the threshold. Exceeding this count is exponentially unlikely in $\kappa $ by the binomial upper tail, and $\theta\ge1/2$.
\item For $\lambda\ge4K$, the probability of a difference is at most $C\theta e^{-c_0\lambda}$. The prefix of length $n/2$ must contain fewer than $K$ disagreements. Conditional on the counts either decision can be positive only with probability at most $C\theta$ by Markov's inequality on the fraction of positive signs.

\end{enumerate}
By \eqref{eq:base},
\[
 \sum_{n>n_0} n \E[Z_n^2\mid p,q]\le
 c\sum_{n>n_0}(1+\lambda d^2) \Prb(F_n\ne F_{n/2})\le C a \kappa .
\]
To see the second bound, for $\lambda\le \kappa /2$ sum bound 1 over dyadic $\lambda$. Above $4K$ use 4. In between, for $\lambda d^2\le \kappa /8$ use 3 at both depths, with at most $O(1+\log(K/\kappa ))$ levels in this range, and also at most $O(1+\log N)$ levels overall. Their minimum is $O(L)$, so $Le^{-c_0 \kappa }$ is bounded for large $C_0$. The band $\kappa /8<\lambda d^2\le 64\kappa $ has constantly many levels with probability at most $C\theta$ by Markov. Beyond it, bound 2 applies to both depths with $\min(\lambda/2,K)\ge\lambda/4$, yielding a summable exponential tail. Finally $c\theta=a$.

Stop the dyadic sum at $n_*\asymp C_2 \kappa \rho/\eps^2$. The conditional absolute bias is bounded by
\[
 |v|\Prb(F_{n_*}\ne I)\le C a\sqrt{\kappa /\min(n_* c,K)}.
\]
For the small product $\ell d^2<8\kappa $, use $\Prb(F_n\ne I)\le C\theta$. Otherwise use 2. Averaging and using $\avg(a/\sqrt c)\le \avg\sqrt a\le\sqrt\rho$ bounds the bias by $C\sqrt{\kappa \rho/n_*}+C\rho\sqrt{\kappa /K}$, below $\eps/2$ for large constants.

If $n_0=1$ the initial classifier is identically zero. Otherwise each initial item satisfies $n_0 a\le \kappa  A\rho=\kappa U\le K/8$ since every $a\le N\rho$. For $\lambda\le4K$ the bounds of the preceding calculation give ${\rm Var}(F_{n_0}\hat v_{n_0})\le C a\kappa /n_0$, by the common variance inequality and splitting at $\lambda d^2=32\kappa $. If $\lambda>4K$, then $\theta\le1/32$ and $I=0$. Conditional on $k$ available signs after capping at $K$, the two-positive argument gives $\Prb(F_{n_0}=1\mid k)\le C\theta^2 e^{-c_6 k}$ for $k\ge \kappa $, zero otherwise. Averaging over $k$ yields $\Prb(F_{n_0}=1)\le C\theta^2 e^{-c_7 K}$ since the chance of fewer than $K$ signs is exponentially small in $\lambda$. As $\lambda\theta\le K/8$, the initial variance bound follows in this case too.

At $n_0>1$ use a sufficiently large constant number of independent replicates for every ID. For increments use $\lceil C' \kappa  A/n\rceil$ independent uniform IDs with replacement. The initial variance is at most a small constant times $\kappa \rho/(N n_0)=O(\eps^2)$, the remaining variance at most $C\rho/(C' A)$. With $n_0=1$ only the increments are needed. All draws are preplanned and cost $O(\kappa AP_*)$. Chebyshev now completes the proof of \cref{th:joint}.

\section{A sufficient condition for inverse-square cost}\label{app:margin}
Suppose $\avg\I\{0<|v|\le t\}\le M t^\beta$ for all $0<t\le1$, with $M\ge1$ and $\beta>0$. Here $v=p-q$ is the physical mean of a signed pair. We give a preplanned upper bound uniform in $N$. This assertion does not require knowledge of a flip rate.

Set $\gamma=\min\{\beta,1\}$, $h_j=2^{-j}$ and $n_j=\lceil32(j+1)h_j^{-2}\rceil$. Use a decision $F_j=\I\{\bar Y_{n_j}\ge h_j\}$ and $F_{-1}=0$. For a uniform ID multiply $F_j-F_{j-1}$ by an independent mean of $h_j^{-2}$ signed pairs on the same item. At a tie the probability of a positive decision at either level is at most $C e^{-16j}$. On $0<|v|\le4h_j$ the conditional second moment is $O(h_j^2)$ and the band has mass at most $C_M h_j^\gamma$. For $|v|>4h_j$, the decisions can differ only if a mean deviates by at least $|v|/2$, which has probability at most $C\exp(-c_0(v/h_j)^2)$. Split this range into shells $2^r h_j<|v|\le2^{r+1}h_j$. In each shell multiply the tail by $C4^r h_j^2$ and the mass bound $C_M2^{r\gamma}h_j^\gamma$. The exponential makes the sum finite, giving a level second moment at most $C_M h_j^{2+\gamma}$. Replacing the second moment factor by $|v|$ in the same argument bounds bias at the final level by $C_M h_J^{1+\gamma}$. Exact ties contribute zero bias.

Choose $h_J\asymp_{M,\beta}\eps^{1/(1+\gamma)}$ for bias below $\eps/2$ and take
\[
       m_j=\left\lceil C_{M,\beta}\eps^{-2}
                 h_j^{2+\gamma/2}/\sqrt{j+1}\right\rceil
\]
independent items per level. The variance is at most a small constant times $\eps^2$ since $\sum_j\sqrt{j+1}\,h_j^{\gamma/2}<\infty$. The same sum bounds cost by $O_{M,\beta}(\eps^{-2})$, including ceiling overhead $O((J+1)h_J^{-2})=o(\eps^{-2})$. Chebyshev proves the claim. For a fixed finite bank a positive minimum nonzero gap always exists unless all items tie. A useful uniform statement over growing banks requires common $M,\beta$.

\section{Measurement and simulation details}\label{app:emp}
\subsection{Independent retesting}
The EmoBench bank contains 200 items each for emotion identification, cause identification and emotional application, with 340 four-option and 260 six-option items. The ToMBench bank contains 598 four-option items. We take the English fields, retain valid option labels and split a target of 600 proportionally across the 20 task strata. Rounding each stratum count independently yields 598. Sampling shuffles within strata in sorted key order with a Python random number generator seeded at zero. We use the model's chat template, request reasoning followed by a parenthesized answer letter, and generate with vLLM in BF16 at temperature 1, top-$p$ 0.95 and a cap of 768 new tokens. The systems are \texttt{Qwen2.5-3B-Instruct} and \texttt{Qwen2.5-3B-Instruct-ToMAP}. The primary extractor prefers a tagged answer, then an answer phrase, then a single unambiguous extracted choice. Missing parses count as wrong. A stricter rule uses the last literal match to \emph{The answer is (X)}, ignoring case and asterisks. Across both stages \resMiss{} completions failed primary extraction and \resCapped{} reached the length cap.

\begin{table}[h]
\caption{Old minus new success on the same 64 selected items in discovery and follow-up. The simultaneous lower bounds (LB) apply to the entire bank. Units are percentage points. $Q$ denotes Qwen and $T$ denotes ToMAP.}\label{tab:retest}
\centering\small
\begin{tabular}{@{}llrrrrrr@{}}
\toprule
&&\multicolumn{3}{c}{Primary extraction}&\multicolumn{3}{c}{Literal extraction}\\
\cmidrule(lr){3-5}\cmidrule(l){6-8}
Bank & Direction & Discovery & Fresh & LB & Discovery & Fresh & LB\\
\midrule
EmoBench & $Q\to T$ & 21.29 & 4.91 & 0.148 & 20.83 & 4.52 & 0.106 \\
EmoBench & $T\to Q$ & 19.92 & 4.71 & 0.127 & 20.38 & 5.13 & 0.171 \\
ToMBench & $Q\to T$ & 19.21 & 2.37 & 0.000 & 18.75 & 2.20 & 0.000 \\
ToMBench & $T\to Q$ & 19.66 & 5.37 & 0.198 & 19.99 & 5.44 & 0.206 \\
\bottomrule
\end{tabular}
\end{table}

The initial stage contains $2\cdot24\cdot(600+598)=57{,}504$ completions. A first split using eight responses for selection and sixteen for estimation gave zero lower endpoints in all four directions. After inspecting this split we used all 24 responses for discovery and fixed the follow-up protocol before collecting new answers. On each bank, sort by primary hit count difference $Q-T$ in descending order, breaking ties by input order. Take the first 64 for $Q\to T$ and the last 64 for $T\to Q$. We collect $2\cdot2\cdot128\cdot64=32{,}768$ fresh completions with disjoint seeds. Both scorers use the same selected IDs.

For selected set $S$ of size $s=64$ write $\hat\Delta_S$ for the validation gap from $k=64$ scores per model and ID. For every fixed $S$, $R\ge (s/N)\avg_S(p-q)$. Conditioning on discovery fixes $S$. Applying Hoeffding to the $2sk$ independent terms of range length $1/(sk)$ gives a lower endpoint
\[
 \frac{s}{N}\left(\hat\Delta_S-\sqrt{\frac{\log(8/.05)}{sk}}\right)_+ .
\]
A union bound gives simultaneous 95\% coverage for two tasks, two directions and two scorers. For the original follow-up we use the eight tails specified before the fresh responses. For \cref{tab:audit} we replace 8 by 14 and add six discovery tails by an unconditional union bound. Conditional validity for every discovery set ensures unconditional validity of the retest bounds. For the discovery bounds in \cref{tab:audit}, changing one score changes either statistic by at most $1/(Nk)$ where $k=24$. McDiarmid's inequality on the $2Nk$ independent scores gives a one-sided radius $\sqrt{\log(14/.05)/(Nk)}$. The retrospective joint endpoints are rounded outwards. The two-tail exploratory calculation in \cref{tab:flips} uses $\delta=.05/2$ separately. A selected-set test certifies a lower bound, whereas \cref{tab:alg} estimates full-bank loss.

\begin{table}[h]
\caption{Initial 24 responses per model and item. The last two columns are $\avg\min(\hat a,\hat b)$ and the one-sided lower endpoint for $\alpha-R$ considering only the two discovery banks. Entries after $N$ are percentages or percentage points.}\label{tab:flips}
\centering\small
\begin{tabular}{@{}lrrrrrrr@{}}
\toprule
Bank & $N$ & $Q$ passes & $T$ passes & $Q$ only & $T$ only & Mean minimum & Lower bound\\
\midrule
EmoBench & 600 & 54.37 & 54.01 & 10.33 & 9.98 & 6.64 & 5.04 \\
ToMBench & 598 & 60.39 & 60.83 & 11.27 & 11.71 & 7.96 & 6.35 \\
\bottomrule
\end{tabular}
\end{table}

\subsection{Matched-table design}\label{app:matched}

\begin{figure}[ht]
\centering
\includegraphics[width=.94\textwidth]{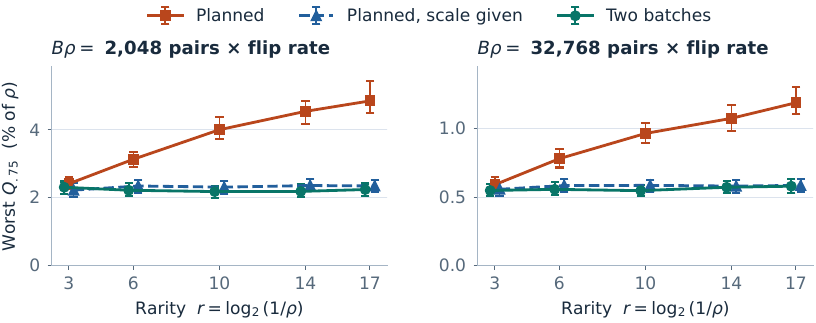}
\caption{Same table, different locations of disagreements. Each point is the largest 75th percentile of absolute error over all activity fractions and loss levels at the indicated rarity. The three designs use the same family-specific statistic. Bars are simultaneous 95\% Monte Carlo intervals over \resNsettings{} cells. Horizontal offsets separate coincident points. The oracle plan knows which fraction of the bank is active but does not know the active IDs.}\label{fig:match}
\end{figure}

We vary the concentration of informative items in the family of \cref{sec:two} while keeping both accuracies at $1/2$ and both off-diagonals at $\rho$. A fraction $t$ of active blocks follow $H_1$ and the rest follow $H_0$, so $R=t\rho$. Every active item has disagreement probability $h=2\rho/w$. The direction is fair at a null item and constant at an alternative item. We use this structure to vary the design while keeping the statistic fixed.

With $D$ disagreements from an item, let $Y$ indicate that both directions occurred. For $v(D)=(1-2^{1-D})_+$ we have $\E[Y\mid D]=(1-t)v(D)$ on independently sampled uniform IDs. We estimate $t$ by $1-\sum Y/\sum v(D)$, clipped to $[0,1]$ and set to $1/2$ at a zero denominator. All three designs know this family. None is told $t$.

\begin{itemize}
\item A \emph{multidepth plan} maximizes the smallest expected total weight $\sum v(D)$ across possible values of $w$ by a linear program over fractions of the budget assigned to each depth.
\item A \emph{scale oracle} optimizes that same criterion after learning $w$.
\item A \emph{two-batch design} spends one third of the budget on single pairs, then divides the rest evenly among items with a disagreement in either direction.
\end{itemize}

We use five values of $\rho$, every dyadic $w$ from $4\rho$ to 1, five values of $t$, and two budgets $B$ in pairs. At the smaller budget and $\rho=2^{-17}$, the multidepth plan's worst error is more than twice that of the two-batch design (\cref{fig:match}). The two-batch upper endpoint lies below the planned lower endpoint in \resNsep{} of ten budget--rarity combinations. All ten comparisons with the scale oracle have overlapping intervals. For this statistic, learning where to revisit largely compensates for ignorance of the activity scale. The optimization criterion is expected weight. The comparison against \emph{all} preplanned estimators in \cref{th:two} concerns the full class, independent of this family-specific statistic.

For $\rho=2^{-r}$ with $r\in\{3,6,10,14,17\}$ use $N=32/\rho$, $w=2^{-j}$ for $0\le j\le r-2$, $t\in\{0,1/4,1/2,3/4,1\}$ and $B\rho\in\{2048,32768\}$. These choices give integer block counts at every scale. The $t$ values are evaluation points and are not disclosed to estimators as a discrete grid. Groups use independent uniform IDs with replacement, treating repetitions of an ID as separate groups. At an active null item, $D$ disagreement directions are fair iid signs so both signs appear with probability $v(D)$. At an alternative item this probability is zero. When $D=0$ the identity holds also for inactive items. A pilot disagreement preserves the fraction $t$ because the two types have identical $h$. The first sign is included in the two-batch statistic.

For depth $k$ the disagreement count conditional on activity is $\mathrm{Bin}(k,h)$. Its probability generating function, including the correction for zero disagreements, gives expected weight per pair
\[
 G_k(w)=\frac{w}{k}\left[1+(1-h)^k-2(1-h/2)^k\right].
\]
The planned design solves $\max_x\min_w\sum_{k\ge2}x_kG_k(w)$ with $\sum_kx_k=1$, $x_k\ge0$. We initialize on rounded geometric depths and add a maximally violated column of the dual until the primal--dual gap is below $10^{-6}$ in units of $\rho$. The search over integer depths is finite since $G_k(w)\le1/k$. Allocate $\lfloor Bx_k/k\rfloor$ groups to depth $k$. The oracle chooses the best depth for the true $w$. The two-batch design uses $m=\lfloor B/3\rfloor$ pilot pairs, then $\lfloor(B-m)/F\rfloor$ more pairs for each of the $F$ disagreements. When no weight is available the family-specific estimate of $t$ is $1/2$.

\begin{table}[t]
\caption{Worst 75th percentile of absolute error as a percentage of $\rho$. The three middle columns use a common statistic tailored to the family. The last uses the general estimator of \cref{tab:alg}.}\label{tab:quant}
\centering\small
\begin{tabular}{@{}rrrrrr@{}}
\toprule
$B\rho$ & $r$ & Planned & Two batches & Scale oracle & General pilot\\
\midrule
2,048 & 3 & 2.41 & 2.31 & 2.22 & 14.52 \\
2,048 & 6 & 3.13 & 2.22 & 2.34 & 15.47 \\
2,048 & 10 & 4.00 & 2.18 & 2.31 & 15.21 \\
2,048 & 14 & 4.54 & 2.18 & 2.36 & 15.32 \\
2,048 & 17 & 4.85 & 2.24 & 2.34 & 15.33 \\
32,768 & 3 & 0.59 & 0.55 & 0.56 & 7.26 \\
32,768 & 6 & 0.78 & 0.56 & 0.58 & 7.55 \\
32,768 & 10 & 0.96 & 0.55 & 0.59 & 7.65 \\
32,768 & 14 & 1.07 & 0.57 & 0.58 & 7.61 \\
32,768 & 17 & 1.19 & 0.58 & 0.59 & 7.60 \\
\bottomrule
\end{tabular}
\end{table}

We simulate sufficient counts using 2,048 independent trials per cell for each family-specific method. Sample a histogram of disagreement counts, then binomial counts of groups with both signs. For $D\ge55$ replace $v(D)$ by one, a change of at most $2^{-54}$. Histograms may be shared across $t$ because their law is independent of $t$. Use the inverse empirical CDF at 0.75. The order statistics at ranks 1,454 and 1,616 bound the population quantile in each cell. Indeed, for $X\sim\mathrm{Bin}(2048,0.75)$, $\Prb(X<1454)+\Prb(X\ge1616)<0.05/1350$. Ties are covered by using strict and weak inequalities on the two sides of the quantile. A union bound and separate maxima of each endpoint over $(w,t)$ give the bars in \cref{fig:match}. The general pilot uses 4,096 trials per cell outside this interval family. \Cref{tab:quant} shows the advantage of knowing the special sign identity on this family.

\subsection{Finite-budget comparisons on model-derived banks}\label{app:floor}

\begin{table}[ht]
\caption{Mean per-bank RMSE in percentage points over \resNpan{} model-derived banks. Equal depth uses the empirical hinge or its Gaussian adjustment. The pilot uses \cref{tab:alg} with a universal bound or the exact flip rate. Lower is better.}\label{tab:panels}
\centering\small
\begin{tabular}{@{}r r r r r@{}}
\toprule
&\multicolumn{2}{c}{Equal depth}&\multicolumn{2}{c}{Two-batch pilot}\\
\cmidrule(lr){2-3}\cmidrule(l){4-5}
Pairs & Hinge & Adjusted & $\rho=1$ & $\rho=\alpha$\\
\midrule
4,096 & 0.485 & 0.360 & 3.440 & 1.652 \\
16,384 & 0.204 & 0.172 & 2.435 & 1.216 \\
65,536 & 0.092 & 0.085 & 1.718 & 0.895 \\
\bottomrule
\end{tabular}
\end{table}

The 358 ordered comparisons exclude four development banks. The largest group consists of $11\cdot10$ directions on each of GSM8K, MATH500 and GPQA Diamond from the archive of \citet{routing}, with 500, 500 and 198 items respectively and 30 responses per model and item. The archived tensors are from revision \texttt{a1b835e9c55c} of the routing oracle release. We use channel \texttt{b\_v2} for GSM8K and GPQA Diamond and \texttt{b\_mathverify} for MATH500. Four comparisons use our first 24 free-text responses on the two banks of \cref{tab:flips} in both directions. Another 24 use conditional probabilities restricted to valid single-letter answers on those tasks, MMLU-Pro, SimpleToM, \href{https://aclanthology.org/2023.findings-emnlp.717/}{Hi-ToM} and \href{https://doi.org/10.1109/TCSS.2024.3497725}{PCEB}. The pairs are $Q,T$ and Qwen2.5-7B-Instruct versus \href{https://huggingface.co/TIGER-Lab/General-Reasoner-Qwen2.5-7B}{General-Reasoner-Qwen2.5-7B}, in both directions. Frequencies and decoder probabilities define fixed simulation worlds. Items and models overlap across comparisons.

For MMLU-Pro we use 1,008 items from the test set, sampling 72 without replacement in each of 14 categories with pandas random state zero per category. SimpleToM uses three questions on each of 200 stories selected uniformly without replacement from the sorted story IDs with Python seed zero. Hi-ToM uses 600 items stratified proportionally by reasoning order, deception and story length with the same rounding and sampling rule as ToMBench. PCEB retains 1,913 single-choice rows with four nonempty choices and a gold label in A--D. All rows are weighted equally. For these six letter-based banks the decoder assigns probabilities by softmax over valid option letters at temperature one. The smallest budget gives at least $\lfloor4096/1913\rfloor=2$ pairs per item in the equal-depth design.

At budget $B$ pairs, equal allocation uses $k=\lfloor B/N\rfloor$ pairs per ID and leaves the remainder unused. For independent counts $x\sim\mathrm{Bin}(k,p)$ and $y\sim\mathrm{Bin}(k,q)$ the plug-in score is $D_+$ with $D=(x-y)/k$. The adjusted score subtracts an estimate of the excess from Gaussian noise,
\[
 D_+-\hat\sigma\left[\phi(D/\hat\sigma)-|D/\hat\sigma|\Phi(-|D/\hat\sigma|)\right],
 \qquad
 \hat\sigma^2=\frac{x(k-x)+y(k-y)}{k^2(k-1)} .
\]
Here $\phi,\Phi$ are the standard normal density and CDF. Use zero correction at zero variance and zero score if $x=0$ or $y=k$. For both rules integrate moments against the product binomial law. For item means $\mu_i$ and variances $\sigma_i^2$, bank RMSE is $\sqrt{(\avg\mu_i-R)^2+N^{-2}\sum_i\sigma_i^2}$. We average RMSEs across banks. The pilot uses 2,048 trials per cell with $\rho=1$ and 1,024 with $\rho=\alpha$. The latter provides the true flip rate as input to the same procedure. The table compares specific finite-budget estimators. Neither the repeated cells nor the ordered directions constitute independent benchmark replications.

\subsection{Comparing fixed and sequential estimators at the same budgets}\label{app:cross}
The fixed-bank comparison also lets us ask how performance depends on the estimator within a design. We compare a split-sample estimator that avoids reusing a selection score, a direct bias adjustment and a finite-budget implementation of the sequential construction. All use the same banks and pair budgets as \cref{tab:panels}.

\begin{table}[h]
\caption{Mean per-bank RMSE in percentage points. The adjusted column is repeated from \cref{tab:panels}. The last column is the mean fraction of sequential runs that reach the cap before completing all levels. Every such run enters the RMSE.}\label{tab:methods}
\centering\small
\begin{tabular}{@{}rrrrr@{}}
\toprule
Pairs & Adjusted equal depth & Cross-fitted equal depth & Sequential & Incomplete\\
\midrule
4,096 & 0.360 & 1.224 & 5.452 & 27.5\% \\
16,384 & 0.172 & 0.349 & 3.670 & 50.5\% \\
65,536 & 0.085 & 0.108 & 3.059 & 92.3\% \\
\bottomrule
\end{tabular}
\end{table}

\paragraph{Cross-fitting.}
We adapt the idea of independent checkpoint selection and valuation in \citet[Appendix F.1.2]{shen} to a pair of models. At equal depth $k$ per model, partition the $k$ responses of each model independently into folds of sizes $\lfloor k/2\rfloor$ and $\lceil k/2\rceil$. For the signed difference $D_j$ of sample means on fold $j$ set $S_j=\I\{D_j>0\}+\tfrac12\I\{D_j=0\}$. The score is
\[
 \tfrac12(S_1D_2+S_2D_1).
\]
We average over all such partitions conditional on the two total success counts. Specifically, given counts $x,y$ and a selection fold of size $s$, the two selection counts $X,Y$ are independent hypergeometric samples of size $s$ from populations of size $k$ containing $x,y$ successes. Use the conditional expectation of
\[
 \left(\I\{X>Y\}+\tfrac12\I\{X=Y\}\right)\frac{x-y-X+Y}{k-s}
\]
and average the two choices of $s$. This eliminates randomness from the split. We integrate the resulting score over independent binomials as above. Unconditionally, the selected model is valued on independent draws. Its expected gain over the new model cannot exceed the gain with perfect selection. Avoiding upward selection bias does not ensure small squared error.

\paragraph{Sequential schedule.}
To instantiate the unspecified constants in the rate result set $\rho=1$ and use nominal $A=U=M=\lfloor B/(65+\lfloor\log_4 B\rfloor)\rfloor$. The three budgets give $M=57$, $227$ and $897$, respectively. For $N\ge M$, set $J=\lceil\log_4 M\rceil$ and use $\lceil M/4^j\rceil$ replicates at levels $0\le j\le J$ in \cref{app:large}. Round $32\log(J+2)$ up to a power of two for $b_*$. Otherwise use the small-bank design of \cref{app:upper} with initial and final depths the powers of two rounding $M/N$ down and $M$ up. Use one initial sweep when the initial classifier is informative, $\lceil M/n\rceil$ later replicates per level and round $32\log(3+\log N)$ up to a power of two for $b_*$. Adjacent decisions share prefixes. Skip the independent valuation if their difference vanishes. We charge every pair, including ties and discarded partial work. At the cap this implementation retains the sum of completed level means. We use 512 trials per bank and budget for the large-bank branch on the public archive, and 4,096 elsewhere.

The sequential schedule spends many calls waiting for disagreement signs. At the largest budget most banks have switched to the small-bank branch and the chosen constants frequently exhaust the cap. The rate proof sets a sufficiently large multiple of expected cost for a confidence guarantee. Inverting a finite budget with the above fixed constants measures implementation error, including truncation. Among the designs in \cref{tab:methods}, the Gaussian adjustment has the smallest average RMSE at each budget.

\section{The broad pilot and its risk}\label{app:broad}

We prove \cref{th:broad} for the same estimator used in \cref{tab:budgets}. A paired observation has four possible outcomes. On one item after $n$ pairs, let $X_n,Y_n$ be the success counts and $H_n,J_n$ the old-only and new-only counts. Thus $d_n=(X_n-Y_n)/n=(H_n-J_n)/n$. For $n>1$ let
\[
 \hat\sigma_n^2=\frac{X_n(n-X_n)+Y_n(n-Y_n)}{n^2(n-1)},\qquad
 g_n=(d_n)_+-\hat\sigma_n\phi(|d_n|/\hat\sigma_n)+|d_n|\Phi(-|d_n|/\hat\sigma_n).
\]
Here $\phi,\Phi$ are the standard normal density and distribution function. The correction estimates the excess from applying the positive part to a noisy mean. For $n=1$ or zero estimated variance use $(d_n)_+$. In the broad pilot set $g_n=0$ whenever $H_n=0$. This additional convention lets the corrected continuation recover a well-defined score even if every possible pilot would stop at zero. Balanced sampling instead sets the score to zero when $X_n=0$ or $Y_n=n$. We check both conventions in \cref{app:controls}.

\subsection{Exact allocation and scoring}
For an integer budget $B\ge2$ in pairs, let
\[
 M=\min\{N,\lfloor B/2\rfloor\},\quad
 m=\max\{1,\min(\lfloor 3B/(4M)+1/2\rfloor,\lfloor B/M\rfloor-1)\},\quad
 D=B-mM,\quad L_B=\lceil8\sqrt{B\rho}\rceil .
\]
Choose $M$ IDs uniformly without replacement in an order independent of the scores. The first batch queries $m$ pairs per ID. The pilot and remainder both have size of order $B$. In particular $mM\ge B/3$ and $D\ge\max(M,B/6)$, by considering $2\le B/M<3$, $3\le B/M<6$ and $B/M\ge6$ in the rounding rule.

An ID is eligible when $H_m>0$ and either $m=1$ or $H_m<m$. The base score for every ID is $g_m$. With no eligible ID, return the average of these scores. Otherwise let $F$ count the eligible IDs and $s=\min(F,L_B)$. When $F>L_B$, permute the eligible IDs uniformly and retain the first $s$. When $F\le L_B$, keep every eligible ID and apply a uniform cyclic shift to their original order. Allocate $\lfloor D/s\rfloor$ further pairs to each retained ID and one more to the first $D\bmod s$. At pooled depth $n_i$, add $(F/s)(\psi_{i,n_i}-g_{i,m})$ to its base score, with $\psi$ as in \eqref{eq:cont}. Average all $M$ scores without projection. The total never exceeds $B$.

At $m=1$, the continuation probability is $H_n/n$. Replacing $g_n$ by the empirical hinge would give $\psi_n=(H_n-J_n)_+/H_n$ on continuation. This equals the direction score in \eqref{eq:trig} evaluated on \emph{all} the disagreements including the trigger. The broad pilot extends this use of the triggering observation to multiple initial pairs.

\subsection{A fixed potential depth}
Write $a=p(1-q)$, $b=(1-p)q$ and $v=(p-q)_+$. Imagine an infinite stream on the item and fix $n\ge m$ independently of the observations. Define $W_n$ to be zero if $H_m=0$, one if $m>1$ and $H_m=m$, and $\psi_n$ otherwise. Let $\mathcal T_n$ be the pooled four-cell counts. Given $\mathcal T_n$, the pilot is a uniform subset of the $n$ pairs. For $\omega=1-\pi_0-\pi_1>0$,
\[
 \E(W_n\mid\mathcal T_n)=\pi_1+\omega\psi_n=g_n,\qquad
 \Var(W_n\mid\mathcal T_n)
 =\frac{\pi_0 g_n^2+\pi_1(1-g_n)^2-\pi_0\pi_1}{\omega}.
\]
If $\omega=0$, the endpoint convention gives $W_n=g_n$ directly.

To see what the mean identity implies under allocation, fix every other item's pilot. Count the eligible items as if the current item were eligible, obtaining $F^\star$. Write $s^\star=\min(F^\star,L_B)$, $n_0=m+\lfloor D/s^\star\rfloor$, $\lambda=(D\bmod s^\star)/s^\star$. These quantities are independent of the current stream. On eligibility the chance of selection cancels $F^\star/s^\star$ in expectation. Conditional on selection, the two depths have probabilities $1-\lambda,\lambda$. On ineligibility both potential scores agree with the base score. The conditional mean contribution of the item, averaging over its stream and allocation, is therefore $(1-\lambda)\E g_{n_0}+\lambda\E g_{n_0+1}$. No step conditions on the observed depth of this item.

\paragraph{Moment bounds.}
We first show, with $0/0$ interpreted as zero in the second expression,
\begin{equation}\label{eq:g-mom}
 \E(g_n-v)^2\le Ca/n,\qquad \E[(ng_n)^2/H_n]\le Cna .
\end{equation}
For $n=1$ this follows directly, since $g_1$ indicates an old-only success and $v\le a$. For $n>1$ abbreviate $H=H_n$, $J=J_n$ and $S=n\hat\sigma_n$. Let $V$ count the less probable of the two agreement types (break ties deterministically). Its probability is at most $\sqrt{ab}$, since the product of the two agreement probabilities is $ab$. Bounding count variances by either successes or failures gives
\[
 S^2\le 2(H+J+2V),\qquad n|g_n|\le H+CS.
\]
The agreement term matters when many pairs are $00$ and many are $11$. If $b\le2a$, use $\E\hat\sigma_n^2=\Var(d_n)\le(a+b)/n$ and Lipschitz continuity of the positive part. The adjustment has magnitude at most $\hat\sigma_n/\sqrt{2\pi}$, and when $H=0$ the empirical hinge already vanishes. For the second bound divide $(ng_n)^2\le C(H^2+H+J+V)$ by $H$ on $H\ge1$ and use $\E(H+J+V)\le Cna$.

Now suppose $b>2a$, so $v=0$. It suffices to prove $\E(ng_n)^2\le Cna$. Since $g_n=0$ unless $H\ge1$, sum over the possible locations of one old-only pair. Conditional on a specified pair being old-only, the other pairs remain independent with their original distribution. Put $\mu=nb$. For $\mu\ge32$, except on an event of probability $Ce^{-c\mu}$,
\[
 H\le5\mu/8,\qquad J\ge3\mu/4,\qquad J+V\le8\mu .
\]
Indeed, the corresponding conditional means are at most $17\mu/32$, at least $31\mu/32$ and at most $2\mu$, so binomial tails apply. On this event $H-J\le-\mu/8$ and $S^2\le C\mu$, whence the Gaussian correction gives $(ng_n)^2\le C\mu e^{-c\mu}$. On the exceptional event use Cauchy--Schwarz and the conditional fourth moment bound $C(1+\mu)^4$ for $ng_n$ from the count moments. Thus its conditional second moment is bounded by an absolute constant. For $\mu<32$ this follows directly from the second moments. Multiplication by $na$ proves \eqref{eq:g-mom}.

\paragraph{Variance of the correction.}
For $0<H<n$ put $x=H/n$. Compare the hypergeometric probability of zero pilot hits with that of one hit and, for $m\ge2$, that of $m$ hits with that of $m-1$. These adjacent ratios imply
\[
 \frac{\pi_0}{\omega}\le\frac{1-x}{mx},\qquad
 \frac{\pi_1}{\omega}\le\frac{x}{m(1-x)}.
\]
The second numerator is zero for $m=1$. Also $|1-g_n|\le C(1-x)$ since $n(1-d_n)\le2(n-H)$, $S^2\le4(n-H)$ and $n-H$ is an integer. Thus the conditional variance is bounded by $C(g_n^2/x+x)/m$, and it vanishes at the endpoints. Taking expectations and using \eqref{eq:g-mom} gives
\begin{equation}\label{eq:w-mom}
 \E(W_n-v)^2\le Ca/m,\qquad |\E W_n-v|\le C\sqrt{a/n}.
\end{equation}

\subsection{From potential depths to the actual budget}
Write $L_0=\min(M,L_B)$. We prove the sharper bound
\begin{equation}\label{eq:broad-risk}
 \E(\widehat R-R)^2\le C\frac{\alpha}{B}
 \left(1+L_0+\I\{M>L_B\}\frac{1+B\alpha}{L_B}\right).
\end{equation}
Pre-generate independent streams and condition on the initial IDs and their order. For each possible depth $n=m+\lfloor D/j\rfloor+e$ with $1\le j\le L_0$ and $e\in\{0,1\}$, form centered partial sums of $W_{i,n}$ over prefixes of the initial order. Here centering takes expectation for the fixed IDs at the fixed potential depth. Let $Z$ be the maximum of the absolute partial sums over all prefixes and depths. Doob's $L^2$ inequality at each depth, summation over at most $2L_0$ depths and averaging over IDs give
\[
 \E Z^2\le C L_0 M\alpha/m
\]
by \eqref{eq:w-mom}. All candidate depths are at least $B/(6L_0)$.

For $F\le L_B$, the recipients of an extra pair form a cyclic interval of eligible items. Ineligible scores agree across depths. Thus we can express the sum over all items using at most three contiguous intervals in the initial order, with a single potential depth on each interval. For $F=0$ take any one depth. The centered contribution to the average is bounded by $6Z/M$. By \eqref{eq:w-mom} and Cauchy--Schwarz the squared contribution of the potential biases is at most $C L_0\sum_{i\in\mathcal I}a_i/(BM)$.

For $F>L_B$ condition on the streams. The average over permutations is a convex combination of two whole-sample averages of $W_{i,n}$ at $n_e=m+\lfloor D/L_B\rfloor+e$ for $e=0,1$. The preceding maximal and bias bounds apply. The permutation adds conditional variance at most
\[
 \frac{CF}{L_B M^2}\sum_{i\in\mathcal I}\sum_{e=0}^1
 (W_{i,n_e}-g_{i,m})^2.
\]
Indeed, each of the two permutation segments of length $r_e$ is a simple random sample, whose sum has variance at most $r_e/F$ times the sum of squared increments. Use $r_0+r_1=L_B$ and bound the variance of the sum by twice the sum of variances. To average the display, expand $F$ as a sum of indicators and drop the restriction $F>L_B$ in the nonnegative bound. The own-item term uses \eqref{eq:g-mom} and \eqref{eq:w-mom}. For different items use independence, eligibility probability at most $ma_j$ and $\E\sum_{i\ne j\in\mathcal I}a_i a_j\le M(M-1)\alpha^2$ under sampling without replacement. The additional term is at most $C\alpha(1+B\alpha)/(BL_B)$.

Finally, if $M<N$, the variance of the sampled item average of $v_i$ is at most $\alpha/M=O(\alpha/B)$. This proves \eqref{eq:broad-risk}. Since $B\rho\ge1$ and $\alpha\le\rho$, it is at most $C\rho^2/\sqrt{B\rho}$. Hence $B\rho\ge C'\tau^{-4}$ suffices for failure probability at most $1/4$ at tolerance $\tau\rho$. This establishes the fixed-fraction assertion of \cref{th:broad}.

\subsection{Proof of the fixed-bank ratio}
Fix the bank, set $k=B/N$ and $c_\gamma=3/4+1/(4\gamma)$. Items with $a_i\in\{0,1\}$ have exact scores under both rules. For all sufficiently large $B$, $M=N$ and $L_B\ge N$. Except on an event of probability at most
\[
 \sum_{0<a_i<1}[(1-a_i)^m+a_i^m],
\]
all items with $0<a_i<1$ are eligible. Couple to the allocation in which they are all eligible, using the same independent cyclic shift. Their depths are $c_\gamma k+O(1)$. For $1\le H<n$ and $m\ge2$, discrete convexity of $\binom Hm+\binom{n-H}m$ gives $\omega\ge m/n$. This is bounded away from zero for the fixed bank. At each coupled depth $\E(\pi_0+\pi_1)=(1-a_i)^m+a_i^m$. Hence the allocation exception, continuation adjustment and extra zero convention change the coupled scores by exponentially small amounts in mean square. The same holds for the balanced endpoint convention on interior items.

Write $u_i=p_i(1-p_i)+q_i(1-q_i)$. At depth $n$ the error multiplied by $\sqrt n$ converges in law to $\sqrt{u_i}\,h_i(Z_i)$ for independent standard normals $Z_i$. Here $h_i(z)=z$ on positive gaps, zero on negative gaps, and
\[
 h_i(z)=z_+-\phi(|z|)+|z|\Phi(-|z|)
\]
at ties, by the central limit theorem and consistency of the estimated scale. The scaled sample mean errors have bounded fourth moments and $\sqrt n\,\hat\sigma_n$ is bounded. This gives convergence of second moments. The common constant
\[
 \Gamma=N^{-2}\E\left(\sum_i\sqrt{u_i}\,h_i(Z_i)\right)^2
\]
includes cross terms from tie biases. It is positive under the stated hypothesis since the odd part of the tie function is $z/2$. Thus $k$ times the balanced MSE tends to $\Gamma$, whereas $k$ times the broad pilot MSE tends to $\Gamma/c_\gamma$, proving \eqref{eq:limit}. The limit holds pointwise in the bank. Its approximation need not be uniform as positive old-only probabilities approach zero.

\section{Allocation experiments and controls}\label{app:controls}

\subsection{The cost of estimating how often to revisit}\label{app:ideal}
The short pilot is useful for separating two sources of variance. At $\alpha>0$, conditional on $F$, the flagged IDs are independent with probabilities proportional to $a_i$. Let $\mu$ and $\sigma^2$ be the mean and variance of $f(\theta_i)$ under this law. Then $\mu=R/\alpha$. With perfect knowledge of each flagged direction score, before projection the estimator has variance
\[
 \frac{\alpha(1-\alpha)\mu^2}{m}+\frac{\alpha\sigma^2}{m}.
\]
The first term is due to the count and the second to the identities of the flags. The mean RMSE of this counterfactual at $\rho=1$ is $\resIdeal$ points, compared with $\resOriginal$ for actual follow-ups. This is a diagnostic. The lower bound that applies regardless of how accurately the direction scores are estimated is \eqref{eq:floor}, obtained from $\widehat R\le F/m$. We sum its right side against the binomial mass function separately for each bank and budget. With the true $\alpha$ used as an upper bound, the floor exceeds squared RMSE of the adjusted equal-depth rule in \resFloorWins{} cells. In the actual simulation this short pilot beats adjusted equal depth in \resNwin{} of \resNcells{} cells (\cref{tab:panels}). Both versions of the pilot use the random factor $F/m$.

\subsection{New item probabilities and fixed design choices}
After comparing pilot fractions $3/8,1/2,5/8,3/4,7/8$ on previously available banks, we fixed $3/4$, the cap, the primary comparator, the models and the budgets before evaluating new questions. We chose the calibration family, smoothing levels, depth shuffle and matched-budget comparison after inspecting results. We treat these as exploratory analyses. We sample 512 distinct prompts each from the Social IQa development set, the four-option single-answer subset of CPsyExam and the MMLU-Pro test set after removing the earlier 1,008 IDs. Deduplicate prompt texts and IDs within task and sample without replacement in this order with Python seed 258309. Use the question and labeled choices in a user message followed by a request to return only the letter of the correct answer, in Chinese for CPsyExam and English otherwise.

The four models are Qwen2.5-3B-Instruct, Qwen2.5-7B-Instruct, \href{https://huggingface.co/meta-llama/Llama-3.1-8B-Instruct}{Llama-3.1-8B-Instruct} and SocialR1-8B \citep{qwen,sr}. We use each tokenizer's chat template with generation prompt, disabling thinking where supported. Each answer letter is a single token. For each of the $4\cdot3\cdot512$ question--model combinations, we compute the final prompt state in BF16, project it onto the option rows of the output head in FP32, and normalize over valid options in FP64 at temperature one. Each bank uses the probability of the gold letter. A comparison is an ordered pair of model laws on one question set. This gives $3\cdot4\cdot3=36$ banks at each budget. We use the stored probabilities only to generate binary observations, calculate the target and evaluate controls. The sampling rule sees the individual responses.

\begin{table}[ht]
\caption{Allocation and scoring controls on the new choice probabilities. Entries are mean per-bank RMSE in percentage points. Shuffled randomizes item destinations. Paired averages the zero-hit convention over pairings. Oracle tunes a scalar on the evaluation truth. Pooled omits the correction in \eqref{eq:cont}.}\label{tab:control}
\centering\small
\begin{tabular}{@{}rrrrrrr@{}}
\toprule
Pairs & Balanced & Shuffled & Paired & Oracle & Pooled & Broad pilot\\
\midrule
4,096 & 0.2704 & 0.2965 & 0.2698 & 0.2673 & 0.2639 & 0.2325 \\
16,384 & 0.1344 & 0.1444 & 0.1344 & 0.1338 & 0.1093 & 0.1045 \\
65,536 & 0.0670 & 0.0707 & 0.0670 & 0.0669 & 0.0540 & 0.0535 \\
\bottomrule
\end{tabular}
\end{table}

\paragraph{Balanced sampling.}
Write $B=kN+r$ with $0\le r<N$. Allocate $k+1$ pairs to a uniform subset of size $r$ and $k$ pairs elsewhere. Let $\mu_{i,j},v_{i,j}$ be the mean and variance of the score on item $i$ at depth $j$, found by summing over two independent binomial counts. Write $\Delta_i=\mu_{i,k+1}-\mu_{i,k}$ and let $\Var_i$ use divisor $N$. Conditioning on the subset gives the mean and variance of the estimate,
\[
 \avg\mu_{i,k}+\frac{r}{N}\avg\Delta_i,\qquad
 \frac{1}{N^2}\left(\sum_i v_{i,k}+r\avg(v_{i,k+1}-v_{i,k})+
 \frac{r(N-r)}{N-1}\Var_i\Delta_i\right).
\]
The last term is the finite-population variance of the sum of mean increments. With zero remainder the design coincides with equal depth.

\paragraph{Scoring controls.}
Given $X_j=x,Y_j=y$, the probability of at least one old-only pair is $1-\binom yx/\binom jx$. For the paired control multiply the Gaussian score by this probability before computing its risk. This is the conditional expectation of the score with the broad pilot's zero-hit convention, averaged over pairings. For the oracle control interpolate linearly from the hinge to the adjusted score with scalar coefficient $\lambda$. The MSE is quadratic in $\lambda$. Values at $0,1,2$ determine its minimum over $\mathbb R$. We grant the balanced design whichever minimum is smaller between the ordinary and paired versions, independently in each cell. This comparison allows information unavailable to an evaluator. For the pooled ablation keep the broad pilot allocation and weights, substituting $g_{n_i}$ for $\psi_{i,n_i}$.

\paragraph{Shuffling the follow-up depths.}
Draw an independent histogram of depths from the broad design under the true bank law. Permute those depths uniformly across IDs and draw a fresh set of responses using that preassigned schedule. Score with the ordinary Gaussian adjustment. The control receives the distribution of depth histograms for free. This test asks whether a random assignment with the same distribution of depths can reproduce the gain under ordinary scoring. The comparison in \cref{app:plans} holds the score fixed to isolate allocation. We use 4,096 trials per bank and budget.

\paragraph{Numerical precision.}
The primary simulations use Philox streams with independent binary outcomes obtained by thresholding 32-bit uniform midpoints. For squared error $Z$ and $T$ trials estimate the simulation standard error of RMSE by $\widehat{\rm sd}(Z)/(2\sqrt{T\bar Z})$. Against the analytic balanced risk, \resSimClear{} of \resNcells{} original cells favor the broad pilot by more than 4.5 such standard errors and \resBreaks{} favor balanced sampling. All \resNewCells{} new cells favor the broad pilot by this margin. This diagnostic measures Monte Carlo precision conditional on the banks. It does not quantify variation over tasks or model training. An independent count-based implementation checked 24 cells, including cases with one pilot pair per item.

\subsection{What changes across observation models?}
\begin{table}[ht]
\caption{Mean RMSE by data source (percentage points). The first three rows split the original banks, and the final three use the new probabilities. Wins count cells where the broad pilot has lower RMSE than the indicated comparator. Each budget contributes one cell per ordered comparison.}\label{tab:cohorts}
\centering\small
\begin{tabular}{@{}lrrrrrr@{}}
\toprule
& & \multicolumn{3}{c}{Mean RMSE} & \multicolumn{2}{c}{Wins against}\\
\cmidrule(lr){3-5}\cmidrule(l){6-7}
Source & Cells & Balanced & Broad pilot & Oracle & Balanced & Oracle\\
\midrule
Public archive & 990 & 0.1979 & 0.1679 & 0.1960 & 990 & 983 \\
Free responses & 12 & 0.4891 & 0.3973 & 0.2985 & 12 & 2 \\
Letter scores & 72 & 0.2207 & 0.1801 & 0.1933 & 68 & 64 \\
Social IQa & 36 & 0.1316 & 0.1037 & 0.1300 & 36 & 36 \\
CPsyExam & 36 & 0.1444 & 0.1186 & 0.1428 & 36 & 36 \\
MMLU-Pro & 36 & 0.1957 & 0.1682 & 0.1952 & 36 & 36 \\
\bottomrule
\end{tabular}
\end{table}

\Cref{tab:cohorts} distinguishes a change of allocation from improvement over a fixed calibration. On the free-response archives a scalar fitted to the exact answer for each bank gives the balanced rule a substantial advantage. We therefore also allow both rules to learn one scalar per budget using the \emph{other} benchmark. For each method minimize MSE averaged over both directions there, with $\lambda\in[0,2]$, then transfer the coefficient. We exchange the roles of EmoBench and ToMBench. The adaptive risks use 65,536 independent trials per cell. On these cells the cap never binds and interpolation between endpoint scores is linear in the correction coefficient. The broad pilot has lower estimated RMSE in all 12 transfers (\cref{tab:transfer}). This exploratory comparison concerns two tasks and a single pair of models.

\begin{table}[ht]
\caption{Transferring calibration between two free-response archives. Each entry averages four RMSEs in percentage points. Calibration uses the other archive's fixed simulation laws.}\label{tab:transfer}
\centering\small
\begin{tabular}{@{}rrr@{}}
\toprule
Pairs & Balanced & Broad pilot\\
\midrule
4,096 & 0.5194 & 0.4632 \\
16,384 & 0.2530 & 0.2344 \\
65,536 & 0.1267 & 0.1195 \\
\bottomrule
\end{tabular}
\end{table}

\paragraph{Positive probabilities near the boundary.}
At the largest budget, \eqref{eq:limit} predicts the public archive ratios with mean absolute error \resPredErr{} (\cref{fig:cover}A). The public and free-response archives have only 30 or 24 draws per model and item. Zero counts can therefore make an item appear deterministic. In a sensitivity analysis we replace every empirical frequency $x/n$ by $(x+c)/(n+2c)$ for $c=1/2,1$, recompute $R$ and rerun the broad design for 8,192 trials per cell. This changes both the target and the frequency of ties near the boundary. In each perturbed bank $\gamma=1$, so \eqref{eq:limit} predicts eventual parity with the standard balanced rule. The narrowing gap in \cref{tab:smooth} illustrates this effect. Giving the balanced rule a bank-specific oracle coefficient can reverse the ordering. The pointwise limit compares procedures with the specified common adjustment.

\begin{table}[ht]
\caption{Sensitivity to smoothing empirical response frequencies. RMSE is in percentage points. Win counts compare the broad pilot with each balanced rule.}\label{tab:smooth}
\centering\small
\begin{tabular}{@{}rrrrrrr@{}}
\toprule
& &\multicolumn{3}{c}{Mean RMSE}&\multicolumn{2}{c}{Wins against}\\
\cmidrule(lr){3-5}\cmidrule(l){6-7}
$c$ & Pairs & Balanced & Broad pilot & Oracle & Balanced & Oracle\\
\midrule
0.5 & 4,096 & 0.6285 & 0.5367 & 0.4025 & 334/334 & 72/334 \\
 & 16,384 & 0.3252 & 0.2967 & 0.1981 & 334/334 & 42/334 \\
 & 65,536 & 0.1568 & 0.1537 & 0.0973 & 309/334 & 3/334 \\
1.0 & 4,096 & 0.8710 & 0.7371 & 0.4466 & 328/334 & 31/334 \\
 & 16,384 & 0.4008 & 0.3791 & 0.2162 & 330/334 & 16/334 \\
 & 65,536 & 0.1959 & 0.1945 & 0.1065 & 276/334 & 0/334 \\
\bottomrule
\end{tabular}
\end{table}

\subsection{General estimators on the common-table family}
We revisit the smaller budget in \cref{app:matched} using estimators that do not use the special sign identity. All methods receive the class bound $\rho$. We retain every $(r,w,t)$ combination at $B\rho=2{,}048$, giving $B/N=64$ pairs per item on average. We simulate the broad pilot, the pooled ablation and balanced sampling for 1,024 trials per cell. For balanced RMSE we also integrate the binomial law. The short pilot uses the existing 4,096 trials. For each trial randomly order the items before allocating remainders. Conditional on an old-only count at a given item, the other three counts follow a multinomial law on the remaining positions. Drawing positive counts by type and skipping groups whose contribution is deterministically zero avoids enumerating the entire population. This compression uses the family only to generate observations.

\begin{table}[ht]
\caption{Worst 75th percentile of absolute error, in units of $\rho$, at $B\rho=2{,}048$. The maximum is over all activity scales and loss levels at each rarity. The four estimators use general scores. The family-specific experiment in \cref{tab:quant} uses percentages of $\rho$ instead.}\label{tab:rarecontrol}
\centering\small
\begin{tabular}{@{}rrrrr@{}}
\toprule
$r=\log_2(1/\rho)$ & Balanced & Pooled & Broad pilot & Short pilot\\
\midrule
3 & 0.130 & 0.127 & 0.127 & 0.145 \\
6 & 0.350 & 0.210 & 0.242 & 0.155 \\
10 & 0.848 & 0.889 & 0.291 & 0.152 \\
14 & 0.926 & 0.994 & 0.294 & 0.153 \\
17 & 0.931 & 0.999 & 0.297 & 0.153 \\
\bottomrule
\end{tabular}
\end{table}

\Cref{tab:rarecontrol} shows why selection matters when old-only events are rare. A group with just one such event in its pooled sample enters follow-up with probability $m/n$. Its ordinary pooled estimate can be small precisely because it receives many extra calls. The continuation score restores the weight of these groups. The broad pilot has lower estimated RMSE than the short pilot in \resHardWins{} of \resHardN{} cells, although the short pilot has the smaller worst quantile at high rarity. The stronger performance of the family-specific score in \cref{tab:quant} relies on knowing the exact conditional law of disagreement signs.

\section{Comparison with results for random populations}\label{app:prior}

\paragraph{Estimating a mixing weight.}
In \citet[Table 1 and Appendix A]{lv}, a coin has bias at least $1/2+\Delta$ or at most $1/2-\Delta$. The target is the population fraction $\lambda$ of positive coins. For constant confidence, fixed $\Delta$ away from the endpoints and small $\lambda$, the adaptive order at additive accuracy $e$ is $\lambda/(e^2\Delta^2)$ in the relative-accuracy regime. The nonadaptive lower bound adds a factor $\log(1/\lambda)$, and the elementary nonadaptive upper bound uses $\log(1/e)$. Taking $e$ a fixed small fraction of $\lambda$ gives the same logarithmic gap as in the large-bank regime of \cref{th:two}. We also use a reduction to stopped single streams.

The parameters play different roles. Set $q=1/2$ and take $p=1/2\pm\Delta$ with positive sign probability $\lambda$. Then $R=\lambda\Delta$ but $\alpha=1/4+(2\lambda-1)\Delta/2$. In particular at $\Delta=1/4$ the loss can vanish with $\lambda$ while the flip frequency stays at least $1/8$. Estimating a rare class weight need not be a rare-flip problem. Conversely, in our common-table construction the loss can change by order $\rho$ without any change in the class of observable one-pair frequencies. The gaps may be arbitrarily small, and the estimand weights each gap by its magnitude.

\paragraph{Estimating the same loss on independently drawn tasks.}
For independent tasks with latent action means, \citet[Theorem G.1 and the following paragraph]{lab} treat the positive part of the difference of two means, precisely the population analogue of $R$. With $J=\log(1/\eps)$, the cost with $r$ batches is of order $\eps^{-2}J\log^{(r)}J$, where each iterated logarithm is floored at one. The sequential order is $\eps^{-2}J$. Their lower bounds permit expected budgets. In their construction the second action is fair and the first action has symmetric deviations from $1/2$, so all four population cell probabilities are $1/4$ under either hypothesis.

For a fixed finite bank, drawing each requested new ID uniformly with replacement simulates the independent-task experiment. Visits to a virtual task reuse its ID with fresh observations. This directly imports upper bounds, and for $\rho=1$ and $N\ge\eps^{-2}$ our two endpoint rates coincide with theirs. The population lower bound does not ensure that each finite sample of tasks under each hypothesis has exactly the same empirical average of the four conditional cell probabilities. Our sign blocks enforce this property before averaging over any random choices. They also allow the one-sided bound $\rho$ and the bank size $N$ to vary independently.

\paragraph{Where the rates differ.}
Let $\rho\to0$ and take $\eps=\rho/\log(1/\rho)$. Then $U=\log^2(1/\rho)$ and $A=U/\rho$. Compare a bank of size $\lceil U\rceil$ with one of size $\lceil A\rceil$. Both require the same order of sequential calls. The preplanned cost increases by a factor of order $\log(1/\rho)/\log\log(1/\rho)$. The receiver of a new observation cannot infer the location of disagreements from the aggregate table even if the table has been supplied exactly. This finite-size effect is distinct from the cost of resolving directional gaps in a population of unlimited size.

\section{Separating allocation from scoring}\label{app:plans}
A design chooses how many pairs to draw on each item. A scoring rule converts those pairs into an estimate. To isolate the first decision we use the mean of the same $g_n$ on all items, including the convention $g_n=0$ when $H_n=0$. The pooled broad pilot uses the same subsampling weights as the corrected pilot, changing only $\psi_n$ to $g_n$. In the free-response studies every eligible item fits under the cap. The comparison between the two broad rules therefore changes only the score on identical observations.

\begin{table}[ht]
\caption{Known probabilities. Mean RMSE in percentage points over 330 public or 36 new ordered banks at each budget. Zero always reports zero, so its RMSE equals $R$ on each bank. The next five columns hold the score fixed. Plan is selected from the multidepth grid. Broad uses the same allocation as the final column, which adds \eqref{eq:cont}.}\label{tab:competitors}
\centering\small
\begin{tabular}{@{}lrrrrrrrr@{}}
\toprule
Banks & Pairs & Zero & Plan & Neyman & Directional & Broad & Stopping & Corrected\\
\midrule
Public & 4,096 & 12.9923 & 0.3418 & 0.3301 & 0.3308 & 0.3294 & 0.3139 & 0.2907 \\
Public & 16,384 & 12.9923 & 0.1683 & 0.1555 & 0.1506 & 0.1451 & 0.1442 & 0.1417 \\
Public & 65,536 & 12.9923 & 0.0840 & 0.0716 & 0.0628 & 0.0713 & 0.0611 & 0.0713 \\
New & 4,096 & 12.5457 & 0.2700 & 0.2492 & 0.2544 & 0.2639 & 0.2440 & 0.2325 \\
New & 16,384 & 12.5457 & 0.1344 & 0.1193 & 0.1133 & 0.1093 & 0.1104 & 0.1045 \\
New & 65,536 & 12.5457 & 0.0670 & 0.0555 & 0.0485 & 0.0540 & 0.0482 & 0.0535 \\
\bottomrule
\end{tabular}
\end{table}

\paragraph{Preplanned schedules.}
We allow a range of depths even when there is no feedback. We use balanced sampling and $5\times7\times14$ templates. Each uses $l\in\{2,3,4,6,8\}$ groups. The deepest contains a fraction in $\{1/16,1/8,1/5,1/3,1/2,2/3,4/5\}$ of all items, rounded to the nearest integer. Split the other items as evenly as possible. Give every item one pair and mix two distributions for the remaining pairs. One is uniform on items. The other gives each member of group $j=0,\ldots,l-1$ weight proportional to $(2l-1)^{j/(l-1)}-1$. Its mixing weight runs over
\[
 .0125,\ .025,\ .05,\ .10,\ .15,\ .20,\ .25,\ .35,\ .45,\ .55,\ .65,\ .75,\ .85,\ 1 .
\]
Interpolate back toward uniform if the largest target depth exceeds $4B/N$. Round cumulative group budgets, spread each within its group as evenly as possible, and permute the depth vector uniformly across IDs. Some templates coincide after rounding. We integrate squared error over the independent outcomes and the random assignment, including covariance from sampling depths without replacement. Balanced wins validation at every budget. This finite search is a control for unequal depths. The lower bounds in \cref{th:two,th:joint} apply to arbitrary schedules and estimators.

\paragraph{Adaptive competitors.}
For an item with $k$ pairs let $x,y$ be the empirical old and new success rates and put $s^2=x(1-x)+y(1-y)$. Neyman allocation assigns the remaining budget in proportion to $s$, or targets a total depth proportional to $s$ subject to the pilot minimum. We allow pseudocounts $0,0.1,0.5$ per outcome for both models. Directional allocation uses weights $s[\eta+(1-\eta)\Phi((x-y)\sqrt{k}/s)]$, with zero weight at $s=0$ and $\eta\in\{0,0.1,0.5\}$.

Early stopping divides the remaining budget into three rounds. Retire an item permanently if $H_k=0$ or if $k>1$ and $H_k=k$. Also retire it if $(y-x)\sqrt{k}>cs$, or in a two-sided variant if $|y-x|\sqrt{k}>cs$, for $c=0.5,1,2$. Divide the round evenly among survivors. We also try the endpoint test alone with two or four rounds. For all weight rules we round cumulative quotas with a common uniform offset and use uniform allocation if all weights vanish. Each pilot uses a fraction $2/8,\ldots,7/8$ of the budget, rounded to a common integer depth between one and $\lfloor B/N\rfloor-1$.

\paragraph{Selection and scoring.}
For each cohort and budget we leave out one task, including all its model pairs in both directions. We minimize mean RMSE on the remaining tasks separately within each family. Adaptive tuning uses 1,024 trials per option and cell, with 16,384 trials on fresh seeds for the selected controls. The broad pilot is unchanged from \cref{tab:budgets}. This comparison follows the initial analysis of the probability banks. At the largest budget, stopping improves on the corrected pilot in \resStopWinsOld/330 public and \resStopWinsNew/36 new comparisons. Across budgets, \eqref{eq:cont} improves on pooling in \resWeakWin/\resNewCells{} new cells. The results in \cref{tab:competitors} compare allocations at a given score, while \cref{tab:transfer,tab:smooth} also vary its calibration.

\section{Audits on freshly generated responses}\label{app:responses}
\paragraph{Two studies.}
Study I uniformly samples 64 distinct questions from each of EmoBench, ToMBench and a 500-question GSM8K bank \citep{gsm}. We compare Qwen2.5-3B-Instruct with its ToMAP variant in both directions. Study II samples 48 items each from EmoBench, SimpleToM \citep{simpletom} and the same GSM8K bank, excluding Study I items on the shared tasks. We retain both directions and add a comparison of the same 3B model with Qwen2.5-7B-Instruct. For the tasks in the order listed and $t=0,1,2$, sampling is without replacement using NumPy's default generator with seeds $626551+t$ and $7315410+t$, respectively. Item exclusion concerns the two free-response studies. The original audit in \cref{tab:audit} can share items but uses separate answers.

\begin{table}[ht]
\caption{Free-response comparisons by task. $d=B/N$ is the average pair budget. Each entry averages RMSE in percentage points over both directions and, in Study II, both model comparisons. The first five procedures use $g_n$. Corrected uses the broad allocation with \eqref{eq:cont}.}\label{tab:livecells}
\centering\small
\begin{tabular}{@{}llrrrrrrr@{}}
\toprule
Study & Task & $d$ & Balanced & Neyman & Directional & Broad & Stopping & Corrected\\
\midrule
I & EmoBench & 8 & 2.276 & 1.355 & 0.968 & 1.655 & 0.841 & 1.867 \\
I & EmoBench & 16 & 1.356 & 0.897 & 0.917 & 1.147 & 0.794 & 1.230 \\
I & GSM8K & 8 & 1.892 & 0.780 & 0.602 & 1.021 & 0.664 & 1.343 \\
I & GSM8K & 16 & 1.148 & 0.427 & 0.442 & 0.710 & 0.409 & 0.812 \\
I & ToMBench & 8 & 2.468 & 1.721 & 1.279 & 1.804 & 1.429 & 1.907 \\
I & ToMBench & 16 & 1.337 & 0.953 & 0.941 & 1.256 & 0.897 & 1.283 \\
II & EmoBench & 8 & 1.766 & 1.450 & 1.185 & 1.465 & 1.226 & 1.584 \\
II & EmoBench & 16 & 1.251 & 0.809 & 0.857 & 1.000 & 0.870 & 1.035 \\
II & GSM8K & 8 & 1.800 & 1.526 & 1.254 & 1.434 & 1.316 & 1.610 \\
II & GSM8K & 16 & 1.429 & 0.862 & 0.922 & 1.122 & 0.848 & 1.190 \\
II & SimpleToM & 8 & 1.739 & 1.327 & 1.052 & 1.418 & 1.112 & 1.556 \\
II & SimpleToM & 16 & 0.998 & 0.893 & 0.772 & 0.958 & 0.696 & 0.994 \\
\bottomrule
\end{tabular}
\end{table}

\paragraph{Answers and budgets.}
We sample complete answers with vLLM in BF16 at temperature one, top-$p$ $0.95$ and a 768-token limit. The grader extracts the answer choice for social reasoning and checks the boxed numeric answer to absolute tolerance $10^{-6}$ for arithmetic. Unparsed answers count as incorrect. Each procedure has a budget of $2Nd$ completions, including the pilot. For $d=8,16$ the broad pilot takes 6 and 12 pairs per item and uses $\rho=1$. Each procedure sees only the prefixes it requests. To pair the comparisons, the same item, model and replicate share a stream across methods, directions and budgets. Study II also shares the 3B stream across model pairs. We generate the union of the required prefixes, including extra responses where a method requests more than the initial depth. No method can inspect another method's answers to choose a depth.

\paragraph{Transferred choices.}
For Study I we select controls by simulation with historical 24-response frequencies from the other social benchmark, using both for GSM8K. The selected Neyman pilot takes 4 or 6 pairs for $d=8,16$ and uses the residual budget with no pseudocount. Directional uses 5 or 8 pairs and $\eta=0$ or $0.5$, respectively. The stopping rule uses the one-sided test with $c=1$ and pilot $d/2$, except for a five-pair pilot at $d=8$ on ToMBench and GSM8K. Study II keeps the choices based on ToMBench, so stopping always starts at $d/2$. The shrinkage row multiplies the balanced paired estimate by a scalar fitted on the historical data, transferred by task and budget in Study I and from ToMBench in Study II. The ordinary adjustment uses only the two marginal counts (\cref{app:broad}). The studies used separate protocols. The control choices preceded inspection of each new set of scores. The primary comparison in Study II tested a separate two-batch rule with learned calibration. It did not consistently beat similarly calibrated stopping and directional rules. We use a common score to compare allocations and report changes to the score separately. The comparison across studies is descriptive.

\begin{table}[ht]
\caption{Physical completions. Totals include references, padding from batched requests and the shared responses generated for all procedures in the respective study. Truncation and parser failures can overlap. The budget for a single audit excludes reference collection.}\label{tab:physical}
\centering\small
\begin{tabular}{@{}lrrrrr@{}}
\toprule
Study & Total & Reference & Padding & Truncated & Unparsed\\
\midrule
I & 291,762 & 73,728 & 7,657 & 118 & 271 \\
II & 240,975 & 82,944 & 13,587 & 359 & 3,008 \\
\bottomrule
\end{tabular}
\end{table}

\paragraph{Reference and uncertainty.}
The studies generated \resGenerated{} answers, including \resRefs{} independent reference answers (\cref{tab:physical}). The reference uses the ordinary adjusted score with 192 responses per item and model. No allocation uses these responses. We compute RMSE across 20 replicate streams per cell in Study I and 12 in Study II, then average across the $3\times2\times2$ and $3\times2\times2\times2$ cells. The cell indices are task, direction, budget and, in Study II, model comparison.

With $g_n$ fixed, broad minus balanced mean RMSE is $\resDeltaI$ and $\resDeltaII$ percentage points. Conditional 95\% bootstrap intervals are $\resIntervalI$ and $\resIntervalII$. We resample whole replicate streams within each task, preserving all shared comparisons, with 12,000 resamples and seeds 2426812 and 772719. The intervals hold the questions and reference fixed. They quantify variation in repeated audits of these banks. They do not cover uncertainty in $R$ or variation across new banks. An independent reference can itself be biased near ties. \Cref{tab:sensitivitylive} checks the comparison using the unadjusted positive part and two disjoint halves of the reference sample.

\begin{table}[ht]
\caption{Sensitivity to the reference, in percentage points. The hinge uses all 192 reference responses. Each half uses the ordinary adjustment with 96. Broad and corrected differ only in the treatment of a continued item.}\label{tab:sensitivitylive}
\centering\small
\begin{tabular}{@{}llrrrr@{}}
\toprule
Study & Reference score & Balanced & Broad & Corrected & Stopping\\
\midrule
I & Reference & 1.746 & 1.266 & 1.407 & 0.839 \\
I & Hinge & 1.530 & 1.085 & 1.215 & 0.749 \\
I & First half & 1.553 & 1.119 & 1.242 & 0.794 \\
I & Second half & 1.702 & 1.227 & 1.366 & 0.838 \\
II & Reference & 1.497 & 1.233 & 1.328 & 1.011 \\
II & Hinge & 1.377 & 1.124 & 1.211 & 0.961 \\
II & First half & 1.586 & 1.324 & 1.425 & 1.073 \\
II & Second half & 1.389 & 1.151 & 1.229 & 1.033 \\
\bottomrule
\end{tabular}
\end{table}

\section{When pooling dilutes the trigger}\label{app:dilution}
Why would a rule that performs well in \cref{tab:live} need a correction? We can answer this using a single scale from the lower bound. Keep the average depth fixed as the bank grows, so estimation of the average can become arbitrarily precise even though most items receive few calls.

\begin{proposition}[Loss of the pilot signal]\label{prop:dilution}
Let $N$ be a multiple of eight, $B=8N$, $\rho\to0$ and $N\rho\to\infty$. Consider equal numbers of items of types
\[
 (p,q)\in\{(2\rho,0),(0,2\rho),(1-2\rho,1),(1,1-2\rho)\}.
\]
Here $P_{10}=P_{01}=R=\rho$. Supply the bound $\rho$ to the broad pilot. Let $\widehat R_{\rm pool}$ use its allocation and subsampling weights with $g_n$ in place of $\psi_n$. Let $\widehat R_{\rm stop}$ use the four-batch stopping rule of Study II with $d=8$ and score $g_n$. Then
\[
 \frac{\widehat R_{\rm pool}}{\rho}\xrightarrow{p}0,\qquad
 \frac{\widehat R_{\rm stop}}{\rho}\xrightarrow{p}0,\qquad
 \frac{\widehat R_{\rm broad}}{\rho}\xrightarrow{L^2}1.
\]
\end{proposition}

\begin{proof}
Only the two losing types can produce an old-only success. On either such type, $H_n$ counts Bernoulli events of probability $2\rho$ and $d_n=H_n/n$. One model is deterministic, so $\hat\sigma_n\le H_n/n$ when $H_n\ge1$. By the normal tail bound, the amount subtracted from the hinge lies between zero and $\hat\sigma_n/\sqrt{2\pi}$. Hence $0\le g_n\le H_n/n$ on these items.

The initial depth $m$ is six for the broad pilot and four for stopping. Write $E=\{i:0<H_{i,m}<m\}$, $F=|E|$, and let $J$ count the items with $H_{i,m}=m$. Then
\[
 F\sim{\rm Bin}\bigl(N/2,1-(1-2\rho)^m-(2\rho)^m\bigr),
 \qquad \E J=N(2\rho)^m/2 .
\]
Consequently $F/(N\rho)\to m$ and $J/(N\rho)\to0$ in probability. We work on $F>0$, whose probability tends to one. Stopping retains exactly $E$ in every round. On each surviving item the pilot contains both a hit and a non-hit, and the new success rate cannot exceed the old one. Thus all later allocations are determined by the pilot and the rounding randomness.

Write $S$ for the items revisited and $s=|S|$. Stopping uses $s=F$ and the broad pilot uses $s=\min(F,\lceil8\sqrt{B\rho}\rceil)$. In either case $s$ diverges in probability. For a set $D$, let $\bar g_m(D)$ denote its average pilot score. Both pooled estimates can be written as
\[
 \frac{J}{N}+\frac{F}{N}\left[
 \bar g_m(E)-\bar g_m(S)+\frac{1}{s}\sum_{i\in S}g_{i,n_i}\right].
\]
The difference of pilot averages vanishes in probability by bounded sampling without replacement conditional on the pilot. For stopping it is identically zero. The minimum final depth on $S$ diverges in probability, since it is at least $6+\lfloor 2N/s\rfloor$ for the broad pilot and $4+4N/F-3$ for stopping. Conditional on the pilot and allocation randomness, the mean of each final score is at most $2\rho+m/n_i$. Markov's inequality now gives convergence of the bracket to zero. The last claim follows directly from \cref{th:broad} since $B\rho\to\infty$.
\end{proof}

\begin{table}[ht]
\caption{Larger RMSE across the two banks with identical paired tables, in units of $\rho$. Each pair of broad scores uses the same observations under the stated upper bound. Balanced and stopping use $g_n$. At each point we simulate $\min(512,\max(48,524288/N))$ trials per bank.}\label{tab:allactive}
\centering\small
\begin{tabular}{@{}rrrrrrrrr@{}}
\toprule
&&&&&\multicolumn{2}{c}{Bound $\rho$}&\multicolumn{2}{c}{Bound 1}\\
\cmidrule(lr){6-7}\cmidrule(lr){8-9}
$1/\rho$ & $B\rho$ & $N$ & Balanced & Stopping & Pooled & Corrected & Pooled & Corrected\\
\midrule
16 & 64 & 128 & 0.525 & 0.496 & 0.320 & 0.422 & 0.320 & 0.422 \\
16 & 256 & 512 & 0.519 & 0.492 & 0.275 & 0.376 & 0.311 & 0.410 \\
16 & 1,024 & 2,048 & 0.508 & 0.487 & 0.333 & 0.280 & 0.303 & 0.401 \\
16 & 4,096 & 8,192 & 0.512 & 0.485 & 0.380 & 0.212 & 0.269 & 0.368 \\
64 & 64 & 512 & 0.778 & 0.834 & 0.671 & 0.541 & 0.671 & 0.542 \\
64 & 256 & 2,048 & 0.782 & 0.834 & 0.705 & 0.451 & 0.668 & 0.535 \\
64 & 1,024 & 8,192 & 0.779 & 0.832 & 0.759 & 0.332 & 0.667 & 0.532 \\
64 & 4,096 & 32,768 & 0.780 & 0.833 & 0.789 & 0.230 & 0.666 & 0.530 \\
256 & 64 & 2,048 & 0.881 & 0.954 & 0.894 & 0.578 & 0.894 & 0.578 \\
256 & 256 & 8,192 & 0.878 & 0.955 & 0.914 & 0.484 & 0.897 & 0.573 \\
256 & 1,024 & 32,768 & 0.873 & 0.954 & 0.933 & 0.333 & 0.895 & 0.568 \\
256 & 4,096 & 131,072 & 0.879 & 0.954 & 0.942 & 0.229 & 0.895 & 0.572 \\
\bottomrule
\end{tabular}
\end{table}

For a comparison with exactly the same observable table, take equal numbers of $(u,u)$ and $(1-u,1-u)$ items with $u(1-u)=\rho$. Both banks have average success probability $1/2$ for each model and off-diagonals $\rho$. The tied bank has $R=0$. \Cref{tab:allactive} reports the larger RMSE across the two banks, a different criterion from the quantiles in \cref{tab:rarecontrol}. At $1/\rho=256$ and $B\rho=4{,}096$, the pooled error under the tight bound comes primarily from underestimating loss on the bank of \cref{prop:dilution}. The corrected error comes primarily from overestimating loss on the tied bank. The proposition concerns the two specified ways of pooling. A stopping rule can retain the pilot evidence in other ways.

\end{document}